\documentclass{article}
\PassOptionsToPackage{table,dvipsnames}{xcolor}
\usepackage{iclr2027_conference,times}

\usepackage{graphicx}
\usepackage{booktabs}
\usepackage{multirow}
\usepackage{makecell}
\usepackage{xspace}
\usepackage{hyperref}
\usepackage{url}

\graphicspath{{figures/}}

\usepackage{amsmath}      %
\usepackage{cleveref}
\usepackage{algorithm}
\usepackage{algpseudocode}
\usepackage{amssymb,bm}
\usepackage{float}

\usepackage{array}         %
\usepackage[table,dvipsnames]{xcolor}  %

\usepackage{subcaption}
\usepackage{amsthm}
\newtheorem{lemma}{Lemma}
\newtheorem{proposition}{Proposition}

\usepackage{pifont}
\newcommand{\cmark}{\ding{51}} %
\newcommand{\xmark}{\ding{55}} %

\usepackage{siunitx}
\usepackage[table]{xcolor}
\definecolor{oursbg}{gray}{0.93}

\usepackage{amsmath,amsfonts,bm}

\def\eqref#1{equation~\ref{#1}}

\def\1{\bm{1}}

\DeclareMathAlphabet{\mathsfit}{\encodingdefault}{\sfdefault}{m}{sl}
\SetMathAlphabet{\mathsfit}{bold}{\encodingdefault}{\sfdefault}{bx}{n}

\newcommand{\OURS}{\textsc{DeCache}\xspace}

\definecolor{ours}{RGB}{26,102,109}   %

\definecolor{ours}{RGB}{0,0,255}

\newcommand{\D}[1]{\textcolor{ours}{#1}} %

\definecolor{bestcolor}{HTML}{8EA9DB}
\definecolor{sbestcolor}{HTML}{D9E2F3}

\newcommand{\best}{\cellcolor{bestcolor}}
\newcommand{\sbest}{\cellcolor{sbestcolor}}

\newcolumntype{C}{>{\centering\arraybackslash}m{1.3cm}}

\colorlet{revcolor}{black}
\newcommand{\rev}[1]{\textcolor{revcolor}{#1}}
\newenvironment{revblock}{\par\color{revcolor}}{\par}

\title{DeCache: Decoupled and Damped Memory Purification for Robust Streaming Video Enhancement}

\author{%
  \hspace*{-\tabcolsep}%
  \begin{minipage}[t]{\textwidth}
    \centering\normalfont
        Rongpeng Zhu$^{1}$,~ Weimin Bai$^{2}$,~ Yixuan Jia$^{3}$,~ Kai Zhao$^{4}$,~ He Sun$^{2\dagger}$\\[2pt]
    \mbox{1. Shanghai Jiao Tong University}\quad
    \mbox{2. Peking University}\quad
    \mbox{3. University of Michigan, Ann Arbor}\quad
    \mbox{4. Kuaishou Technology}
  \end{minipage}%
  \hspace*{-\tabcolsep}%
}

\iclrfinalcopy

\begin{document}
\maketitle
\renewcommand{\thefootnote}{\fnsymbol{footnote}}
\footnotetext[2]{Corresponding author.}
\renewcommand{\thefootnote}{\arabic{footnote}}

\begin{abstract}
Streaming Video Super-Resolution (VSR) relies on causal Key-Value (KV) memory for constant-memory, low-latency inference, but suffers critically from causal cache contamination, where corrupted frames pollute the historical context, causing irreversible error accumulation and hallucination drift.
To address this, we propose DeCache, which introduces a Read-Write Decoupled Routing mechanism to separate the dual roles of each frame: raw degraded inputs anchor current-frame generation for physical fidelity, while model-restored ``pseudo-clean'' representations update the temporal cache to protect future memory.
\rev{Through a causal Gauss-Seidel/Jacobi analysis of a draft-anchored recursive schedule, we prove that its online and offline forms reach the same causal fixed point, and find empirically that one decoupling round gives the best trade-off, whereas iterating further lowers fidelity and over-sharpens.} We further design an Asymmetric Damped KV scheme, using a convex combination for Values to calibrate the perception-distortion trade-off. Finally, a 1-chunk lookahead asynchronous streaming architecture achieves mathematical equivalence to offline one-step decoupling in single-pass online inference. Experiments show DeCache sets new state-of-the-art results in perceptual quality while maintaining competitive full-reference fidelity and temporal consistency.
\end{abstract}

\section{Introduction}
\label{sec:introduction}

Video super-resolution (VSR) aims to reconstruct high-resolution videos from low-resolution observations by exploiting information across frames. Diffusion-based VSR methods exploit generative priors to reconstruct plausible details under complex degradations~\citep{zhou2024upscaleavideo, yang2024mgldvsr, xie2025star, wang2026seedvr2}. Meanwhile, advances in efficient video diffusion have made streaming restoration increasingly practical~\citep{zhuang2026flashvsr, zhang2025infvsr, bai2026instantvir}.
In a streaming setting, a model processes incoming video chunks with bounded temporal context and carries information forward through persistent states, such as a key–value (KV) cache. This memory supports temporal information reuse without processing the entire video at once. Its contents, however, also determine how errors in earlier observations influence later reconstructions.

A central challenge is that memory updates are typically coupled to current-chunk reconstruction. The degraded observation used to reconstruct a chunk also contributes to the states stored for future chunks. Consequently, the cache may preserve degradation alongside useful scene information. This problem becomes particularly visible after a localized corruption: although the incoming observations have recovered, the model can still attend to states formed from damaged content. We refer to this failure mode as causal cache contamination. It motivates a distinction between two roles of the input: providing evidence for the current reconstruction and providing reliable context for future reconstructions.

Using restored outputs to construct memory offers a natural remedy, but introduces a competing risk. A model-generated estimate may suppress degradation while also adding inaccurate textures or altering image structures. Feeding this estimate back as the input to reconstruction can weaken the connection to the original observation and reinforce the model’s own errors. Restoration therefore faces a tension: the raw observation preserves measurement evidence but may contaminate memory, whereas a restored estimate can improve memory quality but carries generative uncertainty. Addressing this tension requires control over both where feedback enters the model and how strongly it influences subsequent predictions. 

We propose \OURS, a training-free framework that decouples current-chunk rendering from temporal memory writing. For each chunk, a rendering pass retains the original low-resolution observation, while a separate memory pass uses a downsampled restored estimate as pseudo-clean conditioning. Because pseudo-clean estimates are imperfect, 
DeCache further damps this feedback through a key/value routing rule that separately controls memory addressing and retrieved content, trading artifact suppression against fidelity.

A further question is how far this feedback should be propagated. We formulate restoration-driven memory updates as a causal trajectory operator and distinguish recursive feedback from refinement using a fixed draft trajectory. Repeated application seeks a self-consistent result, but self-consistency does not guarantee reconstruction fidelity: model-generated details can become evidence for subsequent predictions. Our ablations show that further refinement can reduce full-reference fidelity even as some perceptual scores increase. These observations motivate a single refinement round seeded by the unmodified backbone, which limits the repeated reuse of generated content. 

Although this refinement can be defined using a precomputed video, it does not require full-video storage at deployment. DeCache uses a leading draft stream to generate pseudo-clean conditions and a following rendering stream to consume them. With the required chunk offset and matched inference conditions, this schedule preserves the dependencies of offline one-round refinement while keeping memory and buffering independent of video length. We instantiate DeCache on FlashVSR (Appendix~\ref{app:scope}). DeCache requires approximately three backbone forward passes per streaming step and runs at \rev{$0.44\times$ the throughput of an incrementally decoded baseline with unchanged input lookahead}. Overall, our contributions can be summarized as follows: \textbf{(i)} We formulate causal cache contamination as a memory-update problem in streaming VSR and introduce a training-free separation of observation-conditioned rendering and restoration-conditioned memory writing; \textbf{(ii)} We introduce damped value feedback and analyze the distinction between recursive self-conditioning and draft-seeded refinement, motivating controlled feedback rather than unrestricted iteration; \textbf{(iii)} We provide a $1$-chunk lookahead asynchronous dual-stream architecture that reproduces offline one-round refinement in single-pass online inference, and show state-of-the-art perceptual quality at competitive full-reference fidelity and temporal consistency.

\section{Related Work}
\label{sec:related-work}

\textbf{Recurrent Video Restoration and Propagation Stability.} Video super-resolution exploits temporal information through alignment, recurrent propagation, and attention, as demonstrated by EDVR, BasicVSR/BasicVSR++, and VRT/RVRT~\citep{wang2019edvr,chan2021basicvsr,chan2022basicvsr++,liang2024vrt, liang2022rvrt}. FRVSR explicitly feeds back the preceding HR estimate, after motion compensation and a space-to-depth transformation, together with the current LR frame~\citep{sajjadi2018frvsr, fuoli2023fast}. Stability under recurrent feedback has also been studied: TecoGAN introduces a Ping-Pong training loss to reduce temporal artifact accumulation~\citep{chu2020tecogan}, while Chiche et al. study instability on long, low-motion sequences and introduce MRVSR, which confines Lipschitz constraints to its recurrent subnetwork to preserve the expressiveness of input and output networks~\citep{chiche2022mrvsr}. For real-world degradations, RealBasicVSR introduces input pre-cleaning to mitigate degradation amplification through propagation~\citep{chan2022realbasicvsr}, and FastRealVSR addresses artifacts carried by hidden states using a filtered state pool and input-guided selective attention~\citep{xie2023fastrealvsr}. Learned data assimilation faces the same propagation problem: autoregressive filters carry their own estimates forward and accumulate error over long horizons, which joint-trajectory priors mitigate~\citep{chen2025flowdas,jia2026forcingdas}. These studies address reconstruction feedback and propagation stability through learned architectures or training objectives. DeCache instead investigates how to construct KV memory in a frozen streaming diffusion backbone, separating the LR conditions used for current-chunk reconstruction and memory writing.

\paragraph{Streaming Video Diffusion and Cache Construction.}
Diffusion-based restoration methods, including STAR, DOVE, and SeedVR2, exploit generative video priors~\citep{xie2025star,chen2026dove,wang2026seedvr2}. CausVid and Self Forcing study efficient autoregressive video diffusion and training with model-generated histories, respectively~\citep{yin2025causvid,huang2026selfforcing}. Both methods re-evaluate denoised outputs at zero noise to construct historical KV states. In FlashVSR, however, cache construction also depends on the LR condition, motivating DeCache to modify this condition for memory writing while retaining the original observation for rendering. FlashVSR develops a one-step streaming restoration model that constructs temporal KV states during LR-conditioned inference~\citep{zhuang2026flashvsr}.
Closely related systems also include InfVSR for streaming VSR and InstantViR for causal video restoration \citep{zhang2025infvsr, bai2026instantvir}, whose conditioning pathways and cache designs are discussed in Appendix~\ref{app:scope}. Cache construction has also been treated separately from output generation: Ca$^2$-VDM performs a cache-writing evaluation on denoised latents to obtain KV states shared across subsequent denoising steps~\citep{gao2024ca2}. Other methods revise historical context for different purposes. LongLive rebuilds KV states using generated video and a new prompt to support prompt transitions~\citep{yang2025longlive}, while Steady-Forcing periodically flushes the cache to mitigate accumulated errors in long-horizon nature video generation~\citep{minar2026steadyforcing}. DeCache instead targets memory construction under degraded visual observations. It obtains candidate memory states by changing the LR conditioning of an additional forward pass, while keeping its noise and historical KV cache identical to those of the real-LR rendering pass. This conditions the two computations differently without modifying backbone parameters. Post-training can also correct biases that a distilled few-step video generator inherits from its distillation objective, such as reduced diversity and over-saturation~\citep{chen2026data}, whereas DeCache intervenes only at inference time.

\paragraph{Prediction Feedback and Reconstruction Fidelity.}
Self-conditioning reuses a previous prediction as additional input to a diffusion model~\citep{chen2022analog}. Such feedback is informative but may contain model errors. The same hazard arises in training-data-free blind deconvolution: injecting a model-based estimate into the network input at every iteration ties the solution to that estimate, whereas alternating injection with refinement by the network's own prior remains stable~\citep{pan2026dawn}. In restoration, the perception--distortion trade-off further distinguishes perceptual realism from reference fidelity~\citep{blau2018tradeoff}. DeCache constructs pseudo-clean conditions from a separately computed baseline trajectory and uses one outer refinement round, rather than recursively seeding memory with the refined outputs. The rendering path retains the observed LR input; key-source selection and convex value mixing control which candidate states are committed to memory. We analyze the relationship between draft-seeded refinement and recursive feedback, while treating reconstruction quality as an empirical question rather than a consequence of fixed-point convergence.
\begin{figure*}[t]
    \centering
    \includegraphics[width=0.999\textwidth]{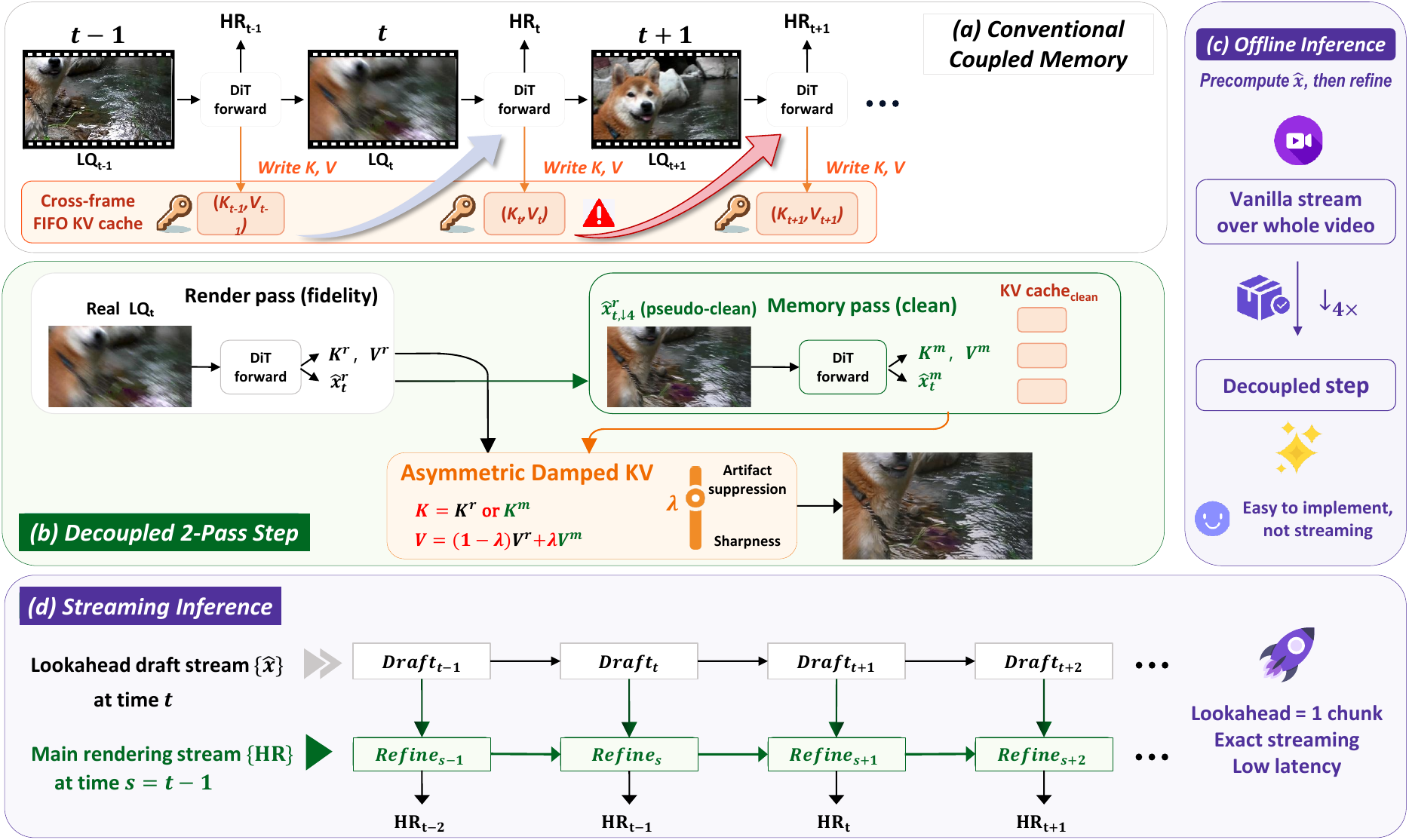}
    \caption{\textbf{Overview of DeCache.}
    (a) In a conventional streaming backbone, one forward pass both renders a chunk and writes its KV
    states, so degraded inputs contaminate the cache.
    (b) The render pass uses the real LQ input, while the memory pass uses a pseudo-clean input
    $\tilde{x}_t$; keys are routed and values mixed with weight $\lambda$ to trade artifact
    suppression against sharpness.
    (c) Offline: precompute $\tilde{x}$ with the vanilla backbone, then run one decoupled pass.
    (d) Streaming: a draft stream runs one chunk ahead of the rendering stream, reproducing the
    offline result exactly with bounded latency and memory.}
    \label{fig:overview}
\end{figure*}

\section{Method}
\label{sec:method}

\subsection{Problem Formulation}
\label{sec:formulation}

\textbf{Streaming restoration.} Given a degraded low-resolution video of $L$ frames, we seek its clean high-resolution counterpart. A block-causal streaming backbone partitions the sequence into
$T$ chunks and emits them one at a time; we write $x=(x_1,\dots,x_T)$ and $y=(y_1,\dots,y_T)$ for the chunk-wise LR input and HR output, so that chunk $t$ is produced by a single denoising step

\begin{equation}
    y_t \;=\; M\!\big(x_t \,;\, \mathcal{C}_{<t}\big),\qquad
    \mathcal{C}_{<t}\;=\;\Phi\!\big(\{h_s\}_{s\in W_t}\big),
    \label{eq:memory}
\end{equation}

where $x_t$ is the real-LR conditioning of chunk $t$, $h_s=(K_s,V_s)$ are the key/value states written by chunk $s$, $W_t=\{s:\max(1,t-k)\le s<t\}$ is the strictly-past window of the length-$k$ FIFO cache, and $\Phi$ is the block-sparse causal attention that assembles them into the memory $\mathcal{C}_{<t}$.

Here $M$ denotes one chunk of the streaming backbone as a black box: it encodes the LR conditioning, runs a single denoising step of the DiT $F$ in latent space, and decodes the result. Unrolling it exposes the memory write we will later modify. With $\bm{z}_t$ the noised latent of chunk $t$, $\bm{c}_t=P(x_t)$ its condition tokens produced by the condition projection $P$, and $\bm{v}_t$ the predicted velocity,

\begin{equation}
\big(\bm{v}_t,\,h_t\big)\;=\;F\!\big(\bm{z}_t;\,\bm{c}_t,\,\mathcal{C}_{<t}\big),
    \qquad
    y_t\;=\;\mathrm{VAE.dec}\big(\bm{z}_t-\bm{v}_t\big),
    \label{eq:unrolled}
\end{equation}

so a single forward pass both renders chunk $t$ and writes its memory: $h_t$ is produced on-the-fly, inside the block stack, from the very conditioning $\bm{c}_t$ that renders the chunk. This coupling is what \OURS{} breaks. The cache is a fixed-length FIFO, giving bounded-latency, bounded-memory streaming.

\textbf{Quality-blind memory propagates degradation.} The write in Eq.~\ref{eq:unrolled} is
unconditional on quality: chunk $s$ commits $h_s$ to the cache whatever its rendering turned out to be, so a chunk whose conditioning yields a poor $y_s$ injects suboptimal key/value states that every chunk reading $s$ then attends to. The effect is general, but it is sharpest---and cleanest to isolate---under a localized corrupted sub-interval $\mathcal{S}=\{s:\,x_s\ \text{corrupted}\}$ (e.g.\ tape tearing, bitstream errors), which contaminates the memory of every chunk whose window still overlaps it:

\begin{equation}
    \mathcal{C}_{<t}\ \text{ carries the corruption}
    \quad\Longleftrightarrow\quad
    W_t\cap\mathcal{S}\neq\varnothing ,
    \label{eq:memory_degradation}
\end{equation}

i.e.\ for all $t$ with $\min\mathcal{S}<t\le\max\mathcal{S}+k$. The damage thus outlives the corrupted input by up to a full cache length. It is most visible on the recovery chunk $t^\star=\max\mathcal{S}+1$: its conditioning $x_{t^\star}$ is already clean, yet $\mathcal{C}_{<t^\star}$ still holds $\{h_s\}_{s\in\mathcal{S}}$, so the output inherits artifacts the input no longer has. This makes $t^\star$ a controlled probe of the memory path alone, the rendering conditioning there is identical across all methods we compare, so any difference in
$y_{t^\star}$ is attributable to what was written into the cache. Our objective is a
memory-writing rule that keeps $\mathcal{C}$ clean while leaving the rendering conditioning $x_t$
untouched, so that recovery and downstream chunks improve without sacrificing faithful reconstruction on clean regions.

\textbf{From corruption detection to an unconditional rule.} A natural first instinct is to detect corrupted chunks and special-case their memory writes: identify $s\in\mathcal{S}$, then substitute a restored pseudo-clean observation for $h_s$. This conditional design, however, only covers the symptom it was built to catch. Memory poisoning is not specific to explicit corruption: any chunk whose conditioning yields a suboptimal rendering---whether from tape damage, blur, difficult texture, or accumulated drift---still writes a suboptimal $h_s$ that propagates downstream. Explicit corruption is simply the sharpest, most easily isolated instance of a broader failure mode, not its only cause. We therefore drop the detection step entirely and adopt an unconditional rule: every chunk's memory is written from the model's own restored output rather than its raw conditioning, regardless of whether that chunk is corrupted. This removes the need for a corruption detector (itself a fragile sub-problem prone to missed and false detections) and additionally guards against silent degradation that a hard corruption label would miss. 

\subsection{Output/Memory Decoupling}
\label{sec:decoupling}

\textbf{Decoupled rendering and memory paths.}
We split the single LR input into two roles: the rendering path keeps the real LR $x$, while only the memory path (the KV-cache write) is seeded by a pseudo-clean feedback $\tilde x$, obtained by re-degrading a separately computed baseline restoration, $\tilde x_t=\downarrow_4(y_t^{(0)})$, where $y^{(0)}$ denotes the trajectory of the undecoupled, vanilla backbone (Sec.~\ref{sec:relaxation}). Because $y^{(0)}$ is computed independently of the decoupled output, there is no circularity between rendering and memory: the memory each chunk reads was written by a stream that never saw the decoupled output at all. \rev{Restricting $\tilde x$ to the memory path matters: using it as the rendering input as well degrades fidelity (Appendix~\ref{app:render_input}).} Formally, Eq.~\ref{eq:unrolled} is re-sourced as two forwards over the same conditioning port:

\begin{equation}
\big(\bm{v}_t,\,K_t^r,\,V_t^r\big)=F\!\big(\bm{z}_t;\,\bm{c}_t,\,\mathcal{C}_{<t}\big),
\big(\,\cdot\,,\,K_t^m,\,V_t^m\big)=F\!\big(\bm{z}_t;\,\tilde{\bm{c}}_t,\,\mathcal{C}_{<t}\big),
    \bm{c}_t=P(x_t), 
    \tilde{\bm{c}}_t=P(\tilde{x}_t).
    \label{eq:decoupled_memory}
\end{equation}

The two passes read the identical memory and differ only in conditioning: the render pass supplies the emitted velocity $\bm{v}_t$, decoded into $y_t$; the memory pass supplies a second, independently-conditioned key/value pair. Both pairs contribute to $h_t=(K_t,V_t)$; Sec.~\ref{sec:kv_routing} defines the combination rule.

Two forwards are necessary rather than incidental: each block's $K,V$ are computed on-the-fly from that block's own input activations, which descend jointly from $\bm{z}_t$ and its conditioning. A clean $h_t$ therefore requires $\tilde{x}_t$ to propagate through the entire stack before its $K,V$ are read---a requirement no post-hoc substitution at the cache boundary can satisfy, since the backbone exposes a single conditioning port per traversal. The only way to obtain both a
clean $h_t$ and a faithful $\bm{v}_t$ is to traverse the stack twice. The cost is one extra forward per chunk; \rev{the cache structure and length are unchanged (runtime and memory are measured in Appendix~\ref{app:efficiency}).} \Cref{alg:decache} gives the full procedure.

\begin{algorithm}[tbp]
\caption{DeCache}
\label{alg:decache}
  \begin{algorithmic}[1]
  \Require LR $\bm{x}$; DiT $F$; condition proj $P$; steps $T$; cache len $k$;\ \D{pseudo-clean cond $\tilde{\bm{x}}=\downarrow_4(\bm{y}^{(0)})$ (vanilla backbone output); mix $\lambda$; key$\in\{\text{real},\text{mem}\}$}
  \State $\bm{z}\sim\mathcal{N}(0,\bm{I})$;\ \ $\mathcal{C}\gets\varnothing$
  \For{$t=0$ \textbf{to} $T-1$}
    \State $\bm{c}_t\gets P(\bm{x}_t)$
    \State \D{$\tilde{\bm{c}}_t\gets{P}(\tilde{\bm{x}_t})$ \Comment{$\tilde{\bm{x}}$ condition (for MEMORY pass)}}
    \State $(\bm{v}_t,\D{K^{r}_t,V^{r}_t})\gets F(\bm{z}_t;\bm{c}_t,\mathcal{C})$ \Comment{OUTPUT pass: real LR}
    \State \D{$(\,\cdot\,,K^{m}_t,V^{m}_t)\gets F(\bm{z}_t;\tilde{\bm{c}}_t,\mathcal{C})$ \Comment{MEMORY pass: $\tilde{\bm{x}}$}}
    \State \D{$K_t \gets
    \begin{cases}
        K^{r}_t & \text{key}=\text{real} \\
        K^{m}_t & \text{key}=\text{mem}
    \end{cases}$}
    \State \D{$V_t\gets(1-\lambda)V^{r}_t+\lambda V^{m}_t$ \Comment{Mixed-V}}
    \State $\mathcal{C}\gets\mathrm{FIFO}_k(\text{append}(\mathcal{C},(K_t,V_t)))$
    \State $\hat{\bm{z}}_t\gets\bm{z}_t-\bm{v}_t$
  \EndFor
  \State 
  \Return $\mathrm{VAE.dec}(\{\hat{\bm{z}}_t\})$
\end{algorithmic}
\end{algorithm}

\subsection{Asymmetric Damped KV: Trading Artifact Suppression for Sharpness}
\label{sec:kv_routing}

Both pairs contribute to $h_t=(K_t,V_t)$, combined as

\begin{equation}
K_t \;=\;
\begin{cases}
K_t^r & \text{key}=\text{real}\\
K_t^m & \text{key}=\text{mem}
\end{cases},
\qquad
V_t \;=\; (1-\lambda)\,V_t^r + \lambda\,V_t^m,
\qquad
h_t=(K_t,V_t),
\label{eq:kv_routing}
\end{equation}

Keys set memory addressing; values set the retrieved content once that address is fixed. Our Asymmetric Damped KV scheme routes $K_t$ discretely between the two passes and damps $V_t$ continuously with a single scalar $\lambda\in[0,1]$, since $\tilde x_t$ is itself an imperfect estimate and need not be trusted outright. $\lambda\to0$ keeps $V_t$ close to the real-LR rendering; $\lambda\to1$ leans on the pseudo-clean memory pass. We fix $\text{key}$ and $\lambda$ per dataset from a sweep (Fig.~\ref{fig:ablation_rounds_and_hyperparameter}, Appendix~\ref{app:configurations}). \rev{$\lambda$ follows the severity of the corruption, and Appendix~\ref{app:configurations} also evaluates a single configuration ($K^{\mathrm{mem}}$, $\lambda{=}0.15$) on all benchmarks.} Convex value mixing is motivated by MSE--$W_2$ perception--distortion theory~\citep{freirich2021theory}.

\subsection{The Feedback is a Relaxation; Its Fixed Point is the Wrong Target}
\label{sec:relaxation}

Collecting all chunks into $Y=(y_1,\dots,y_T)$ turns the per-chunk decoupling of
Eq.~\ref{eq:decoupled_memory} into a whole-trajectory operator,

\begin{equation}
\big(\mathcal{M}(Y)\big)_t \;=\; M\!\Big(x_t;\,\Phi\big(\{\downarrow_4(y_s)\}_{s\in W_t}\big)\Big).
\end{equation}

\rev{At the frame level, the memory pass of chunk $s$ also reads four seed frames that belong to chunk $s{+}1$, because the backbone's input window leads its output by four frames. The recursive schedule holds these frames at a fixed draft $D$ (we use $D=Y^{(0)}$) and takes all other seed frames from $Y$. We write $\mathcal{M}_D$ for this draft-anchored operator (Appendix~\ref{app:relaxation}); it} admits two schedules:

\begin{itemize}
    \item \textbf{Online, single pass}: one causal sweep in which chunk $t$'s memory draws on chunks $s<t$ already decoded earlier in the same sweep. This is a Gauss--Seidel iteration of \rev{$\mathcal{M}_D$}.
    \item \textbf{Offline, $N$ rounds}: round \rev{$n$} freezes the previous trajectory as the memory seed, \rev{$Y^{(n)}=\mathcal{M}_D(Y^{(n-1)})$}, with $Y^{(0)}$ the trajectory of the undecoupled, vanilla backbone (Eq.~\ref{eq:unrolled} run without decoupling). This is a Jacobi, or Picard, iteration.
\end{itemize}

Both schedules solve the same self-consistency condition. Because \rev{each chunk of $\mathcal{M}_D(Y)$ depends only on strictly earlier chunks of $Y$, this condition has a unique solution $Y^\star_D = \mathcal{M}_D(Y^\star_D)$,}
which the offline schedule reaches exactly after finitely many rounds and the online schedule computes in a single sweep, with no \rev{further assumption on the backbone} (\Cref{prop:finite-conv} and~\Cref{prop:online-eq-offline}, Appendix~\ref{app:relaxation}). \rev{The result holds for $\mathcal{M}_D$ and not for the unmodified operator that takes every seed frame from $Y$, and $Y^\star_D$ depends on the draft.} The two schedules are therefore the same trajectory computed in two ways, not two distinct methods; \rev{in Fig.~\ref{fig:ablation_rounds_and_hyperparameter}, successive offline rounds approach the online result.} Crucially, this shared fixed point is itself a fidelity-degrading target: full-reference fidelity decreases monotonically with each round, and iterating toward convergence drives the output toward an over-sharpened, hallucinated solution (Fig.~\ref{fig:ablation_rounds_and_hyperparameter} and Fig.~\ref{fig:relaxation-qualitative-corrupt}, Appendix~\ref{app:relaxation-why-worst}).
We therefore never iterate to convergence. Our configuration is the first Jacobi iterate, $\mathrm{it}_1$: \rev{$Y^{(1)} = \mathcal{M}_D(Y^{(0)})$ with $D=Y^{(0)}$}, a single decoupled pass seeded by the
vanilla trajectory. It retains the clean-memory recovery gain and attains the best aesthetic-oriented scores at a fraction of the fidelity cost of further iteration. The optimal operating point is therefore the earliest informative iterate, not the limit.

\subsection{Deployment: an Exact Streaming Realization of $\mathrm{it}_1$}
\label{sec:deployment}

Although $\mathrm{it}_1$ is defined offline, its seed $Y^{(0)}$ precomputed by running the vanilla backbone once over the entire video, it can be realized exactly as a single causal stream. The key is that $Y^{(0)}$ depends only on the vanilla stream's own real-LR cache
$\mathcal{C}^{\mathrm{base}}_{<t}$ and is independent of the decoupled output $Y^{(1)}$, so there is no output$\leftrightarrow$memory circular dependency between the two streams. Running the vanilla stream one chunk ahead of the decoupled stream therefore supplies every memory frame in time: by the time chunk $t$'s decoupled pass needs $\downarrow_4(y_t^{(0)})$, the vanilla stream has already produced it. The decoupled rendering thus always reads a clean past memory, with no approximation (Algorithm~\ref{alg:streaming-decache}). This yields a deployable single pass with \rev{constant input lookahead} and bounded memory, whose output matches the offline $\mathrm{it}_1$ frame-for-frame. \OURS{} assumes a backbone with a managed streaming KV cache and a persistent LQ conditioning pathway; we characterise this class in Appendix~\ref{app:scope}.

\section{Experiments}
\label{sec:experiments}

\subsection{Experimental Setup}

\textbf{Datasets and Base Model.} We evaluate DeCache on five benchmarks: TAPE \citep{agnolucci2024tape}, BSCV \citep{liu2023bscv}, BSD \citep{zhong2023bsd}, AbsoluteDegradation \citep{jastrzkebski2026absolutedegradation}, and SRWOV/real \citep{mao2025mambaofr}. We select benchmarks with severe and heterogeneous degradations to assess robustness (Appendix~\ref{app:benchmarks}), where unreliable observations can compromise both current-frame reconstruction and the temporal memory used for subsequent frames. Representative examples are shown in Fig.~\ref{fig:benchmark_examples}. All experiments are conducted at a $4\times$ upscaling factor. We instantiate DeCache on the pretrained FlashVSR \citep{zhuang2026flashvsr} backbone without additional training or parameter updates. Detailed dataset configurations, preprocessing procedures, and inference settings are provided in Appendix~\ref{app:benchmarks}.

\textbf{Baselines.} We compare DeCache with STAR \citep{xie2025star}, DOVE \citep{chen2026dove}, SeedVR2 \citep{wang2026seedvr2}, FlashVSR, and InstantViR \citep{bai2026instantvir}, covering representative diffusion-based video super-resolution and restoration methods. The unmodified FlashVSR backbone serves as the primary baseline for isolating the effect of the proposed memory-update mechanism. 

\textbf{Evaluation Metrics.} We evaluate three complementary aspects: (1) reconstruction fidelity: PSNR and SSIM; (2) perceptual quality: LPIPS \citep{zhang2018lpips}, NIQE \citep{mittal2012niqe}, MUSIQ \citep{ke2021musiq}, CLIP-IQA \citep{wang2023clipiqa}, FasterVQA \citep{wu2022fastervqa}, and DOVER \citep{wu2023dover}; and (3) temporal consistency: $E_{\mathrm{warp}}$ \citep{lai2018ewarp} and tOF \citep{chu2020tof}. Reference-based metrics are reported only on benchmarks with GT.

\begin{table}[htbp]
    \centering
    \footnotesize
    \renewcommand{\arraystretch}{1.2}
    \setlength{\tabcolsep}{3pt}
    \caption{\textbf{Quantitative comparison of our method against state-of-the-art methods across multiple datasets.} The \colorbox{bestcolor}{best} and \colorbox{sbestcolor}{second best} results are highlighted.}
    \label{tab:main_results_final}
    \resizebox{\textwidth}{!}{%
    \begin{tabular}{c | c | C C C C C C}
        \Xhline{1pt}
        \scriptsize Dataset & \scriptsize Metric &
        \scriptsize STAR &
        \scriptsize DOVE &
        \scriptsize SeedVR2 &
        \scriptsize FlashVSR &
        \scriptsize InstantViR &
        \scriptsize Ours \\
        \hline
        \multirow{6}{*}{SRWOV/real}
        & NIQE$\downarrow$ & 5.415 & 5.622 & 5.291 & \sbest 5.000 & 5.882 & \best 4.843 \\
        & MUSIQ$\uparrow$ & 46.86 & 58.04 & 56.91 & \sbest 63.15 & 53.66 & \best 64.19 \\
        & CLIP-IQA$\uparrow$ & 0.3457 & 0.5166 & 0.5221 & \sbest 0.6503 & 0.4577 & \best 0.6555 \\
        & FasterVQA$\uparrow$ & 0.4072 & 0.5397 & 0.4419 & \sbest 0.5544 & 0.3976 & \best 0.5613 \\
        & DOVER$\uparrow$ & -3.64 & -2.20 & -2.47  & \sbest 1.38 & -5.79 & \best 1.94 \\
        \hline
        \multirow{6}{*}{\makecell{AbsoluteDegradation\\(real)}}
        & NIQE$\downarrow$ & 5.256 & 4.607 & 4.535 & \sbest 3.275 & 6.429 & \best 3.149 \\
        & MUSIQ$\uparrow$ & 38.71 & 45.24 & 43.68 & \sbest 59.83 & 32.74 & \best 62.15 \\
        & CLIP-IQA$\uparrow$ & 0.2734 & 0.3379 & 0.3300 & \sbest 0.5391 & 0.2370 & \best 0.5718 \\
        & FasterVQA$\uparrow$ & 0.3101 & 0.4455 & 0.3060 & \sbest 0.6382 & 0.1676 & \best 0.6647 \\
        & DOVER$\uparrow$ & -3.85 & -3.99 & -5.28 & \sbest -2.09 & -9.89 & \best -0.47 \\
        \hline
        \multirow{8}{*}{BSCV}
        & PSNR$\uparrow$ & 23.82 & \best 27.05  & 25.10 & 23.11 & \sbest 26.95 & 22.59 \\
        & SSIM$\uparrow$ & 0.7487 & \best 0.8437 & 0.7840 & 0.6966 & \sbest 0.8318 & 0.6843 \\
        & LPIPS$\downarrow$ & 0.2594 & \sbest 0.1855 & 0.2687 & 0.3039 & \best 0.1766 & 0.2995 \\
        & NIQE$\downarrow$ & 5.153 & 5.200 & 4.571 & \sbest 3.696 & 5.314 & \best 3.518 \\
        & MUSIQ$\uparrow$ & 55.34 & 54.55 & 58.10 & \sbest 67.00 & 51.41 & \best 68.13 \\
        & CLIP-IQA$\uparrow$ & 0.3162 & 0.3547 & 0.4017 & \sbest 0.5574 & 0.3135 & \best 0.5911 \\
        & FasterVQA$\uparrow$ & 0.8034 &  0.7869 & 0.7864 & \sbest 0.8391  & 0.6859 & \best 0.8393 \\
        & DOVER$\uparrow$ & 9.94 & 8.60 & 9.82 & \sbest 10.77  & 6.16 & \best 11.92 \\
        & E$_\text{warp}$$\downarrow$ & 4.825 & \best 2.266 & 4.113 & 4.389 & 4.03 & \sbest 3.963 \\
        & tOF$\downarrow$ & 2.145 & \sbest 1.828 & 2.123 & 2.821 & \best 1.471 & 2.792 \\
        \hline
        \multirow{8}{*}{TAPE}
        & PSNR$\uparrow$ & 19.70 & \best 21.24 & 20.51 & 20.24 & \sbest 20.89 & 20.08 \\
        & SSIM$\uparrow$ & 0.6021 & \best 0.6737 & 0.6338 & 0.6248 & 0.6284 & \sbest 0.6343 \\
        & LPIPS$\downarrow$ & 0.4373 & 0.3137 & 0.3546 & \best 0.2706 & 0.3706 & \sbest 0.2799 \\
        & NIQE$\downarrow$ & 4.615 & 6.154 & 4.353 & \best 4.089  & 5.243 & \sbest 4.145 \\
        & MUSIQ$\uparrow$ & 44.40 & 52.61 & 54.69 & \sbest 70.91 & 48.90 & \best 72.28 \\
        & CLIP-IQA$\uparrow$  & 0.2806 & 0.3394 & 0.3522 & \sbest 0.5848 & 0.3407 & \best 0.5995 \\
        & FasterVQA$\uparrow$ & 0.6068 & 0.6587 & 0.6002 & \sbest 0.7908 & -- & \best 0.7940 \\
        & DOVER$\uparrow$ & 2.48 & 5.27 & 3.82 & \sbest 8.98  & 0.44 & \best 9.32 \\
        & E$_\text{warp}$$\downarrow$ & 3.33 & \best 1.22 & 5.31         & 3.52 & 5.22 & \sbest 3.31 \\
        & tOF$\downarrow$ & 2.106 & \best 0.992 & 2.826   & 1.476   & 3.919 & \sbest 1.457 \\
        \hline
        \multirow{10}{*}{\makecell{AbsoluteDegradation\\(synthetic)}}
        & PSNR$\uparrow$ & 18.59 & \best 19.17  & 17.95 & 17.72 & \sbest 18.99 & 17.77 \\
        & SSIM$\uparrow$ & 0.5209 & \best 0.5566 & 0.4958 & 0.4772 & \sbest 0.5477 & 0.4791 \\
        & LPIPS$\downarrow$ & 0.4635 & 0.3706 & \best 0.3395 & 0.3622 & 0.4196 & \sbest 0.3605 \\
        & NIQE$\downarrow$ & 4.968 & 4.173 & 3.280 & \sbest 3.108 & 5.984 & \best 3.099 \\
        & MUSIQ$\uparrow$ & 40.31 & 49.24 & 58.33 & \sbest 60.73 & 37.41 & \best 61.73 \\
        & CLIP-IQA$\uparrow$  & 0.2043 & 0.2397 & 0.3843 & \sbest 0.4495 & 0.1948 & \best 0.4728 \\
        & FasterVQA$\uparrow$ & 0.3528 & 0.5275 & \sbest 0.5653 & 0.5565 & 0.2127 & \best 0.5760 \\
        & DOVER$\uparrow$ & -4.29 & -3.00 & -1.23  & \sbest -1.04 & -7.16 & \best 0.09 \\
        & E$_\text{warp}$$\downarrow$ & 21.65 & \best 14.22 & 22.36 & 20.87 & 20.96 & \sbest 20.49 \\
        & tOF$\downarrow$ & 3.817 & \sbest 3.763 & 3.853 & 4.846 & \best 3.456 & 4.838 \\
        \hline
        \multirow{10}{*}{BSD}
        & PSNR$\uparrow$ & 21.92 & \sbest 24.60 & 24.07 & 21.63 & \best 25.13 & 21.69 \\
        & SSIM$\uparrow$ & 0.6763 & \best 0.7644 & 0.7365 & 0.6551 & \sbest 0.7583 & 0.6572 \\
        & LPIPS$\downarrow$ & 0.3552 & 0.3112 & \best 0.2786 & 0.3285 & \sbest 0.2834 & 0.3306 \\
        & NIQE$\downarrow$ & 5.639 & 6.118 & 5.537 & \best 4.938 & 6.347 & \sbest 4.994 \\
        & MUSIQ$\uparrow$ & 36.69 & 39.46 & 41.98 & \sbest 56.97 & 36.54 & \best 58.53 \\
        & CLIP-IQA$\uparrow$ & 0.2184 & 0.2248 & 0.2035 & \sbest 0.3811 & 0.1938 & \best 0.4057 \\
        & FasterVQA$\uparrow$ & 0.5854 & 0.5962 & 0.6161 & \sbest 0.6207 & 0.5035 & \best 0.6213 \\
        & DOVER$\uparrow$ & 0.25 & -0.21 & 0.74 & \sbest 1.74 & -1.64 & \best 2.17 \\
        & E$_\text{warp}$$\downarrow$ & 9.69 & 8.75 & 7.28 & 7.46 & \best 3.92 & \sbest 5.26 \\
        & tOF$\downarrow$ & 7.063 & 6.957 & \sbest 6.006 & 9.035 & \best 2.967 & 8.957 \\
        \Xhline{1pt}
    \end{tabular}%
    }
\end{table}

\setlength{\tabcolsep}{1pt}
\renewcommand{\arraystretch}{0}

\begin{figure*}[t]
    \centering
\includegraphics[width=\linewidth]{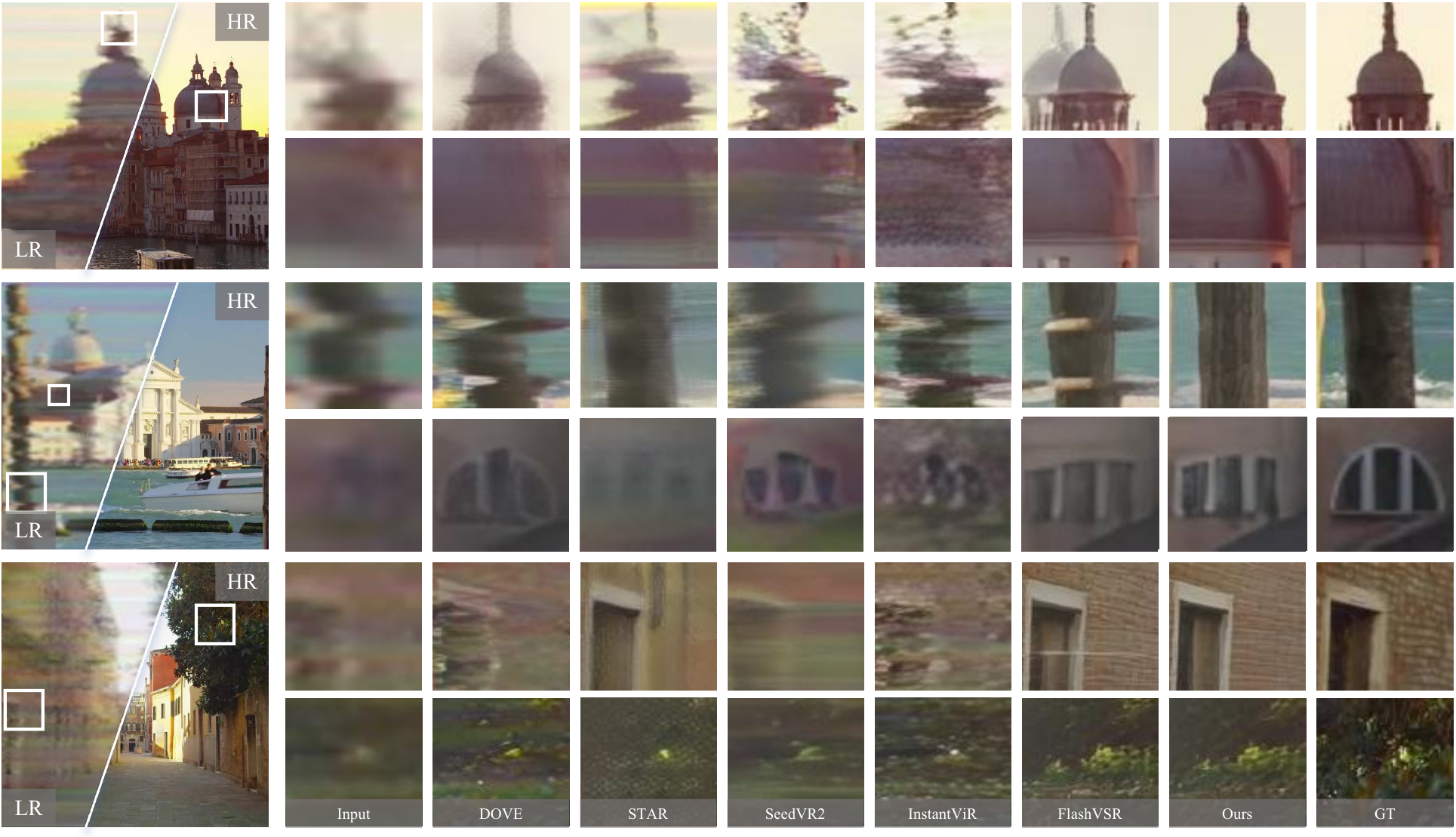}
    \caption{Qualitative comparison for video super-resolution on real-world videos. }
    \label{fig:qualitative}
\end{figure*}

\subsection{Comparison with State-of-the-Art Methods}

\textbf{Quantitative Results.} As shown in Tab.~\ref{tab:main_results_final}, \OURS maintains fidelity closely competitive with existing approaches on paired-reference benchmarks, within a modest margin of regression-oriented methods such as DOVE and STAR, despite the latter being explicitly optimized for pixel-level reconstruction. This confirms that our method introduces substantially stronger generative capability without a disproportionate cost to reconstruction accuracy. For perceptual quality, \OURS achieves top-1 or top-2 performance across the majority of datasets and no-reference metrics, with a particularly clear margin on the real-world, no-reference benchmarks, demonstrating strong generalization to authentic degradations beyond the synthetic distributions seen during training.

\textbf{Temporal Consistency.} We evaluate temporal consistency from both a pixel-level perspective and an optical-flow consistency perspective. As shown in Tab. 1, \OURS achieves Ewarp and tOF scores comparable to or better than the baselines, indicating that our method maintains stable and coherent temporal behavior over long sequences without sacrificing frame-to-frame consistency from the added perceptual enhancement.

\textbf{Qualitative Results.} Fig.~\ref{fig:qualitative} presents visual comparisons. \OURS effectively handles complex real-world degradations, producing sharper and more realistic results. For example, in the first sample, the input suffers from severe ghosting artifacts caused by motion, and FlashVSR still exhibits residual ghosting and blurring around moving objects (e.g., the foreground pole), whereas our method successfully eliminates these ghosting artifacts and recovers sharp, well-defined structures. More visual results are provided in the supplementary material.

\rev{\textbf{Efficiency.} \OURS is training-free and plug-and-play. It costs a fixed constant factor per streaming step (three backbone forwards and two decoder invocations against one of each), giving $0.44\times$ the throughput of a FlashVSR baseline with the same incremental decoding, at unchanged input lookahead. Compute time to first output and per-chunk latency are about $2.1\times$ and $2.5\times$ the baseline's. Cost varies little across the configurations of Tab.~\ref{tab:config}. See Appendix~\ref{app:implementation_details}.}

\subsection{Ablation Study}

Our ablation study examines three factors: the number of refinement rounds, the value-mixing weight $\lambda$, and the source of cached keys.

\begin{figure}[t]
  \centering
  \includegraphics[width=\linewidth]{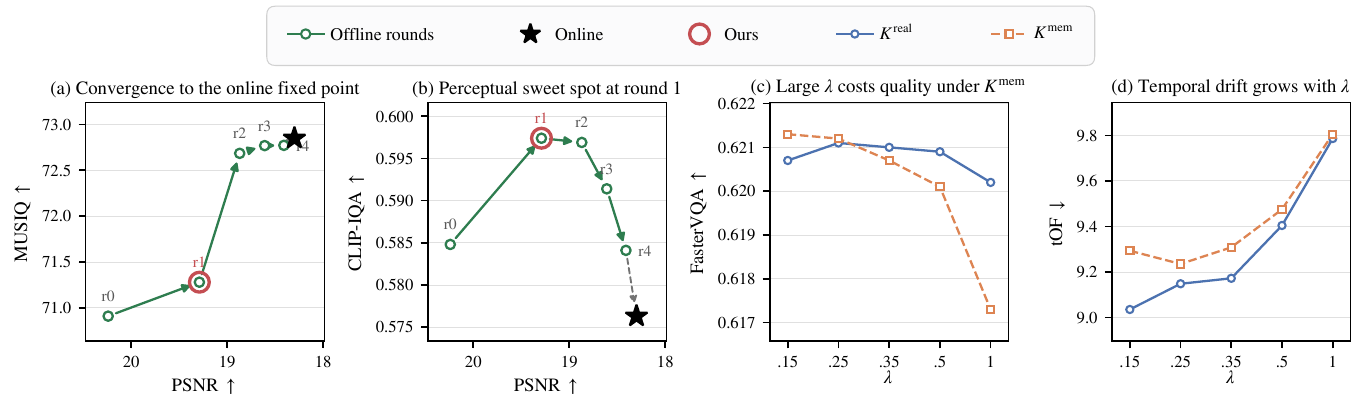}
  \vspace{-4pt}
    \caption{\textbf{Ablations.}
    \textbf{(a,b)} Round ablation on TAPE.
    \textbf{(a)} PSNR and MUSIQ move monotonically from round~0 toward the recursive online schedule.
    \textbf{(b)} The aesthetic-oriented CLIP-IQA score peaks at round~1 and declines through rounds~2--3 toward the online value, marking a perceptual sweet spot.
    \textbf{(c,d)} Joint ablation of the value-mixing weight $\lambda$ and key source ($K^{\mathrm{real}}$ vs.\ $K^{\mathrm{mem}}$) on BSD, one refinement round.}
\label{fig:ablation_rounds_and_hyperparameter}
\end{figure}

\textbf{Why $\mathrm{it}_1$ and Not the Fixed Point}. 
Fig.~\ref{fig:ablation_rounds_and_hyperparameter} (a,b) sweeps the offline Jacobi iteration from round~0 (unmodified backbone) to round~4 ($Y^{(4)}$) and compares it against the recursive online schedule. Full-reference fidelity decreases monotonically with each round\rev{, moving toward the value of the online schedule}. Aesthetic-oriented metrics instead reach their best value at $\mathrm{it}_1$. We adopt $\mathrm{it}_1$ as our default, which captures most of the perceptual gain at a fraction of the fidelity cost of further iteration.

\textbf{Value-mixing weight and key source.}
Fig.~\ref{fig:ablation_rounds_and_hyperparameter} (c,d) sweeps $\lambda \in \{0.15, 0.25, 0.35, 0.5, 1\}$ together with the source of cached keys, $K^{\mathrm{real}}$ vs.\ $K^{\mathrm{mem}}$, on BSD, with the refinement round fixed at~1. Final configurations are reported in Appendix~\ref{app:configurations}\rev{, together with the selection principle, the tuning videos, and a single configuration evaluated on all benchmarks. Appendix~\ref{app:additional_baselines} compares against a shortened cache, an additional restoration pass, and rendering from the draft.}

\section{Conclusion}
\label{sec:conclusion}

We identified causal cache contamination as a failure mode of streaming video restoration: because a single forward pass both renders a chunk and writes its key--value states, degraded observations persist in memory after the input itself has recovered. DeCache addresses this without training by conditioning rendering on the original observation and memory writing on a
pseudo-clean estimate, with damped value feedback trading artifact suppression against fidelity. \rev{We further showed that the online and offline forms of a draft-anchored recursive schedule share a unique fixed point, which depends on the draft,} and found empirically that iterating toward it reduces fidelity, whereas a single draft-seeded round,
realized exactly in streaming with a one-chunk lookahead, captures most of the perceptual gain. Across benchmarks with severe synthetic and real-world degradations, DeCache improves perceptual quality over its FlashVSR backbone while keeping fidelity and temporal consistency competitive\rev{, at the cost of additional compute and memory}.

\section*{AI Use Statement}
In this work, we did not use generative AI tools for research ideation, experimental design, methodology development, or writing the core content of this paper. We used generative AI tools only for minor grammar and language polishing of the manuscript text. We have reviewed all AI-assisted text to ensure it accurately reflects our original intent and findings. We take responsibility for the final content of this work, including text, claims, or artifacts produced with the aid of generative AI.

\section*{Ethics Statement}

This work does not involve sensitive personal data or experiments with human subjects. Our experiments are conducted on publicly available datasets that are widely adopted in prior research and do not contain personally identifiable information (see Appendix~\ref{app:benchmarks} for the full list). We do not foresee any ethical concerns raised by the proposed method. All claims and findings in this paper are reported honestly and transparently.

\section*{Reproducibility statement}

DeCache is training-free and introduces no learned parameters; it is applied to the publicly released pretrained FlashVSR checkpoint~\citep{zhuang2026flashvsr}. The method is fully specified in Sec.~\ref{sec:method}, with pseudocode for the offline and streaming variants
in \Cref{alg:decache} and \Cref{alg:streaming-decache}. Proofs of the convergence and schedule-equivalence results are given in Appendix~\ref{app:relaxation}. Dataset versions,
splits, frame counts, and preprocessing are described in Appendix~\ref{app:benchmarks}.
Evaluation uses publicly available implementations of all reported metrics. Code is provided in the supplementary material.

\bibliography{iclr2027_conference}
\bibliographystyle{iclr2027_conference}

\newpage
\appendix

\section{Implementation Details}
\label{app:implementation_details}

We implement streaming \OURS by interleaving reference reconstruction, memory purification, and rendering. The reference condition is generated and
consumed incrementally, while each rendering step receives the same refined history as in the offline computation. This section presents the schedule and its equivalence argument, followed by resource
measurements. \Cref{alg:streaming-decache} summarizes the implementation.

\subsection{Causal Execution Schedule}
\label{app:streaming}

\paragraph{Temporal alignment.}
We use zero-based frame and step indices, with $T$ streaming steps. Let $I_t$ and $J_t$ be the LR input and decoded-output frame intervals at step $t$, respectively. For the evaluated backbone,
\[
\begin{aligned}
 I_0&=[0,24], & J_0&=[0,20],\\
 I_t&=[8t+17,8t+24], & J_t&=[8t+13,8t+20]\quad(t\geq1).
\end{aligned}
\]
All intervals are inclusive. Let $\mathcal{C}_{t}$ denote the refined KV state after writing step $t$,
with eviction handled by the backbone's fixed FIFO window, and let $\mathcal{C}_{-1}$ be empty. The memory condition $\tilde{x}$ is constructed from the independent reference reconstruction.

After reference step $t$, this condition is available through frame $8t+20$. Memory construction for step $t-1$ requires frames only through $8(t-1)+24=8t+16$. We therefore execute
\[
 \mathrm{REF}(t)\;\longrightarrow\;\mathrm{MEM}(t-1)
 \;\longrightarrow\;\mathrm{OUT}(t).
\]
The reference computation produces the next seed chunk; $\mathrm{MEM}(t-1)$ reads $\mathcal{C}_{t-2}$ and commits $\mathcal{C}_{t-1}$; and $\mathrm{OUT}(t)$ renders from the real LR input and $\mathcal{C}_{t-1}$. At $t=0$, the memory operation is omitted. At the end of a finite clip, the last memory write can also be omitted because no later output consumes it. The implementation thus performs $3T-1$ DiT evaluations and $2T$ incremental decoder calls.

\paragraph{Preserving the input-frame requirements.}
The reference and rendering computations at iteration $t$ consume the same LR window. The schedule therefore requires no additional LR-frame lookahead beyond the backbone's chunk dependencies. The memory write is delayed in execution order until its reference condition is available; it is still completed before the rendering computation that needs it. The additional processing cost is
captured by the runtime measurements in Appendix~\ref{app:efficiency}.

\paragraph{Algorithm notation.}
In~\Cref{alg:streaming-decache}, $\bm z_t$ denotes the fixed noise slice for step $t$, reused by its reference, rendering, and memory evaluations.
$\mathcal D_{\mathrm{base}}$ and $\mathcal D_{\mathrm{out}}$ denote incremental reference and rendering decoding, including the same framewise output postprocessing as offline. The causal states are maintained separately as described in Appendix~\ref{app:memory}. $\mathrm{Eval}_t$ evaluates $F$ at step $t$ and returns its prediction and complete candidate KV stores after the backbone's capacity-$k$ FIFO update. It leaves the incoming history unchanged until an explicit assignment commits a candidate; returned stores are therefore assigned directly, without a second append or FIFO operation.

\paragraph{Equivalence to offline refinement.}
Consider offline and interleaved executions with identical weights, per-step noise, real LR and seed tensors, position indices, initialized projection and decoder states, FIFO rules, and numerical operations. Both executions maintain separate causal states for the logical streams while sharing their weights. The reference stream then reproduces the offline reference condition. Equivalence of the refinement computation follows by induction. Step zero starts with the same empty cache. If the incoming cache for step $s$ agrees, the real-condition and seed-condition computations produce the same rendering output and cache candidates in both executions. Applying the same key selection
and value mixture yields the same $\mathcal{C}_{s}$. Moving its construction
from after offline output $s$ to before interleaved output $s+1$ preserves every input to that operation. The output latents and their corresponding decoder histories consequently agree. 

\paragraph{Damped values and key selection.}
In the algorithm, $q$ selects the key source and $\lambda$ denotes the value-mixing coefficient $\lambda_V$ reported in the experiments. For real and memory candidates $A$ and $B$, respectively, the helper operations are
\[
\mathrm{Select}_q(A,B)=
\begin{cases}
A,&q=\mathrm{real},\\
B,&q=\mathrm{mem},
\end{cases}
\qquad
\mathrm{Mix}_{\lambda}(A,B)=
\begin{cases}
A,&\lambda=0,\\
(1-\lambda)A+\lambda B,&0<\lambda<1,\\
B,&\lambda=1.
\end{cases}
\]
These operations act blockwise on the complete candidate stores. The real candidates $(\bar K,\bar V)$ from $\mathrm{OUT}(s)$ are retained until
$\mathrm{MEM}(s)$ executes at iteration $s+1$. Both candidates are computed from the same incoming history $\mathcal{C}_{s-1}$, so the implementation
applies the same whole-tensor mixture as the offline version. Selecting real keys uses the retained rendering-pass keys. The candidates are released after the write. For $q=\mathrm{mem}$ and $\lambda=1$, both helpers select the memory candidates directly, so the unused real candidates may remain empty.

\begin{algorithm}[tbp]
\caption{Streaming DeCache}
\label{alg:streaming-decache}
\begin{algorithmic}[1]
    \Require LR stream $\bm{x}$; DiT $F$; projections $P_{\mathrm{base}},P,\tilde P$
    \Require Number of streaming steps $T$; cache capacity $k$;
        mix $\lambda\in[0,1]$; $q\in\{\mathrm{real},\mathrm{mem}\}$
    \State Sample fixed noise $\bm{z}$;\quad
        $\mathcal C_{\mathrm{base}},\mathcal C\gets\varnothing$
    \State $\tilde X\gets\varnothing$;\quad
        $(\bar K,\bar V)\gets(\varnothing,\varnothing)$
        \Comment{rolling seed; pending real candidates}
    \State Initialize independent projection and decoder states
    \For{$t=0$ \textbf{to} $T-1$}
        \State $(\bm v_t^b,K^b,V^b)\gets
            \mathrm{Eval}_t(\bm z_t;P_{\mathrm{base}}(\bm x[I_t]),
            \mathcal C_{\mathrm{base}})$
            \Comment{$\mathrm{REF}(t)$}
        \State $\mathcal C_{\mathrm{base}}\gets(K^b,V^b)$
        \State $\bm y_t^b\gets\mathcal D_{\mathrm{base}}(\bm z_t-\bm v_t^b)$
        \State Append $\mathcal B(\bm y_t^b,\bm x[J_t])$ to $\tilde X$
            \Comment{same seed construction as offline}
        \If{$t>0$}
            \State $s\gets t-1$
            \State $(\,\cdot\,,K^m,V^m)\gets
                \mathrm{Eval}_s(\bm z_s;\tilde P(\tilde X[I_s]),\mathcal C)$
                \Comment{$\mathrm{MEM}(t-1)$}
            \State $K_s\gets\mathrm{Select}_q(\bar K,K^m)$;\quad
                $V_s\gets\mathrm{Mix}_{\lambda}(\bar V,V^m)$
            \State $\mathcal C\gets(K_s,V_s)$
                \Comment{commit before rendering step $t$}
            \State $(\bar K,\bar V)\gets(\varnothing,\varnothing)$
            \State Release seed chunks preceding the next memory window
        \EndIf
        \State $(\bm v_t,K^r,V^r)\gets
            \mathrm{Eval}_t(\bm z_t;P(\bm x[I_t]),\mathcal C)$
            \Comment{$\mathrm{OUT}(t)$; leave $\mathcal C$ unchanged}
        \If{$t<T-1$ \textbf{and}
            $(q=\mathrm{real}\ \textbf{or}\ \lambda<1)$}
            \State $(\bar K,\bar V)\gets(K^r,V^r)$
                \Comment{retain for $\mathrm{MEM}(t)$ next iteration}
        \EndIf
        \State \textbf{emit} $\mathcal D_{\mathrm{out}}(\bm z_t-\bm v_t)$
    \EndFor
\end{algorithmic}
\end{algorithm}

\subsection{Shared Weights and Bounded State}
\label{app:memory}

The reference, memory, and rendering computations share one frozen set of model weights. Each conditioning stream keeps its own convolutional state, and the
reference and rendering decoder streams keep independent causal states. The reference and refinement KV stores have fixed FIFO capacity. When required, the rendering cache candidates are retained for one iteration, and seed chunks are released after their last use. These recurrent states and the seed window have bounded size with respect to video length.

We implement this schedule with four memory optimizations: directly reusing the rolled cache returned by the backbone; sharing conditioning-projection
weights while swapping stream states; materializing cache slices to release unused parent storage; and keeping a rolling seed window. Together they reduce
peak allocated memory from $14.68$ to $9.81$\,GiB at $512\times512$, and from
$36.24$ to $23.29$\,GiB at $1280\times640$
(Tab.~\ref{tab:memopt}).

\begin{table*}[t]
\centering
\caption{Peak allocated GPU memory (GiB) across implementation stages,
for 180 input frames yielding 173 outputs. All rows use
$K=K^{\mathrm{mem}},\lambda_V=1$ and six timed runs per resolution.}
\label{tab:memopt}
\small
\renewcommand{\arraystretch}{1}
\setlength{\tabcolsep}{6pt}
\begin{tabular}{lrr}
\toprule
Implementation & $512\times512$ & $1280\times640$ \\
\midrule
Initial & 14.68 & 36.24 \\
Cache handling and shared projections & 10.06 & 24.06 \\
Including a rolling seed window & 9.81 & 23.29 \\
\bottomrule
\end{tabular}
\end{table*}

For the file-based benchmark, the loader preloads the upsampled LR input and latent noise, and output images accumulate in host memory. These full-clip buffers are distinct from the bounded recurrent state. At $512\times512$, the bf16 input and noise tensors contribute approximately $1.5$ and $0.03125$\,MiB
per stored frame, respectively, accounting for most of the remaining length-dependent GPU allocation. Their measured effect is reported in Appendix~\ref{app:length_scaling}.

\subsection{Efficiency Protocol and Results}
\label{app:efficiency}

\begin{revblock}
\paragraph{Protocol.}
We benchmark all four configurations of Tab.~\ref{tab:config} and two FlashVSR baselines: the default one, which decodes after chunk processing, and one with the same per-chunk incremental decoding as \OURS. All rows are measured in one environment on one NVIDIA A800-80GB, using bf16 model computations, batch size one, one denoising step, and no VAE tiling. We fix seed zero and set \texttt{sparse-ratio=2}, \texttt{kv-ratio=3}, and \texttt{local-range=11}. For each method and dataset, we report the median of six runs: two timed repetitions per clip following one discarded warm-up. We use TAPE clips 000, 013, and 016, and BSCV clips 00bd64cb00, 012257ffcf, and 01475d1fe7. Temporal preprocessing maps each 180-frame input to 173 output frames, the numerator used for FPS.

Methods run in separate processes, with model loading excluded from timing and CUDA synchronization bracketing each measurement. Timing includes input loading and preprocessing, streaming reference and seed construction, inference, decoding, color correction, and conversion to host-resident images; disk writes are excluded. Per-run peak allocated and reserved GPU memory includes model weights. We also report two latencies. \emph{First} is the compute time until the first chunk reaches host memory, and \emph{Chunk} is the median time for each later 8-frame chunk. Both exclude the time a live source needs to deliver the input frames; this input lookahead is the same for all streaming methods.

\paragraph{Throughput, latency, and memory.}
Table~\ref{tab:efficiency} reports the measurements. Throughput is about $0.44\times$ that of the incrementally decoded baseline at both resolutions and in all four configurations, and wall time is about $2.3\times$. Time to first output is about $2.1\times$ the baseline's and steady-state chunk latency about $2.5\times$: an identical input lookahead does not imply identical processing latency. Cost is nearly independent of the configuration, with throughput varying by less than $1.5\%$. All four configurations run three backbone forwards and two decoder invocations per step, and differ only in whether render-pass candidates are kept. Settings with $K^{\mathrm{real}}$ or $\lambda<1$ keep these candidates, and the implementation retains only the newest window of them until the memory pass writes it. These settings cost at most $0.26$\,GiB (TAPE) and $0.82$\,GiB (BSCV) more allocated memory than $K^{\mathrm{mem}},\lambda=1$. Choosing the key source and $\lambda$ per dataset is therefore a quality decision that does not change the cost.

\begin{table*}[t]
\centering
\color{revcolor}
\caption{\rev{Throughput, latency, and median peak GPU memory on 180 input / 173 output frames. Wall is the median wall time. Alloc. and Resv. denote peak tensor allocation and caching-allocator reservation in GiB. First and Chunk are the compute time to the first output chunk and the median time per later 8-frame chunk. \OURS-Lite uses the dataset's configuration from Tab.~\ref{tab:config}.}}
\label{tab:efficiency}
\small
\renewcommand{\arraystretch}{1}
\setlength{\tabcolsep}{6pt}
\begin{tabular}{lrrrrrr}
\toprule
Method & FPS & Wall (s) & Alloc. & Resv. & First (s) & Chunk (s) \\
\midrule
\multicolumn{7}{c}{TAPE, $512\times512$} \\
\midrule
FlashVSR, decode after processing & 20.27 & 8.53 & 8.00 & 10.02 & -- & -- \\
FlashVSR, incremental decoding & 20.80 & 8.32 & 7.43 & 9.48 & 0.91 & 0.35 \\
\OURS, $K^{\mathrm{real}}$, $\lambda=0.5$ & 9.06 & 19.09 & 10.05 & 12.55 & 1.93 & 0.85 \\
\OURS, $K^{\mathrm{mem}}$, $\lambda=0.15$ & 9.10 & 19.02 & 9.87 & 12.67 & 1.89 & 0.85 \\
\OURS, $K^{\mathrm{real}}$, $\lambda=1$ & 9.14 & 18.93 & 9.87 & 12.29 & 1.92 & 0.84 \\
\OURS, $K^{\mathrm{mem}}$, $\lambda=1$ & 9.10 & 19.02 & 9.79 & 12.30 & 1.92 & 0.85 \\
\OURS-Lite, $K^{\mathrm{real}}$, $\lambda=0.5$ & 11.27 & 15.35 & 9.01 & 11.51 & 1.45 & 0.68 \\
\midrule
\multicolumn{7}{c}{BSCV, $1280\times640$} \\
\midrule
FlashVSR, decode after processing & 6.49 & 26.65 & 17.64 & 23.32 & -- & -- \\
FlashVSR, incremental decoding & 6.69 & 25.85 & 15.85 & 22.11 & 2.89 & 1.06 \\
\OURS, $K^{\mathrm{real}}$, $\lambda=0.5$ & 2.90 & 59.67 & 24.03 & 31.01 & 6.09 & 2.65 \\
\OURS, $K^{\mathrm{mem}}$, $\lambda=0.15$ & 2.91 & 59.45 & 23.48 & 31.05 & 6.08 & 2.64 \\
\OURS, $K^{\mathrm{real}}$, $\lambda=1$ & 2.94 & 58.83 & 23.48 & 30.79 & 6.07 & 2.61 \\
\OURS, $K^{\mathrm{mem}}$, $\lambda=1$ & 2.92 & 59.25 & 23.21 & 30.69 & 6.08 & 2.63 \\
\OURS-Lite, $K^{\mathrm{mem}}$, $\lambda=0.15$ & 3.62 & 47.79 & 20.14 & 28.54 & 4.69 & 2.10 \\
\bottomrule
\end{tabular}
\end{table*}

\paragraph{A lower-cost variant.}
\OURS-Lite decodes only the reference stream with FlashVSR's TCDecoder. Relative to the incrementally decoded baseline, it reduces the extra runtime and the extra allocated memory of \OURS by about $35\%$ and $40\%$, respectively. On TAPE its quality differs from full \OURS by $+0.02$\,dB PSNR, $-0.0005$ LPIPS, $+0.07$ MUSIQ, and $+0.002$ CLIP-IQA.

\subsection{Memory Scaling with Clip Length}
\label{app:length_scaling}

We also measure prefixes at four lengths (Tab.~\ref{tab:sweep}). With the same incremental decoding, the baseline grows at the same $1.55$\,MiB per input frame as \OURS and uses $2.4$--$2.6$\,GiB less allocated memory at every length. The faster growth of the default baseline ($5.38$\,MiB per frame) comes from decoding after chunk processing: the difference in growth is due to the decoding strategy, not to \OURS. The memory of \OURS is bounded in the same way as the baseline's, at a constant additional cost. \OURS is therefore a trade-off: it spends additional compute and memory to obtain the quality changes in Tab.~\ref{tab:main_results_final}.

\begin{table*}[t]
\centering
\color{revcolor}
\caption{\rev{Peak allocated GPU memory (GiB) on prefixes of one TAPE clip at $512\times512$. Growth is the endpoint finite-difference rate over the measured interval, in MiB per input frame.}}
\label{tab:sweep}
\small
\renewcommand{\arraystretch}{1}
\setlength{\tabcolsep}{6pt}
\begin{tabular}{lrrrrr}
\toprule
Input frames & 100 & 200 & 400 & 733 & Growth \\
\midrule
FlashVSR, decode after processing & 7.76 & 8.08 & 8.70 & 11.08 & 5.38 \\
FlashVSR, incremental decoding & 7.31 & 7.46 & 7.77 & 8.27 & 1.55 \\
\OURS, $K^{\mathrm{real}}$, $\lambda=0.5$ & 9.93 & 10.09 & 10.38 & 10.89 & 1.55 \\
\OURS, $K^{\mathrm{mem}}$, $\lambda=0.15$ & 9.76 & 9.91 & 10.21 & 10.71 & 1.55 \\
\OURS, $K^{\mathrm{real}}$, $\lambda=1$ & 9.75 & 9.91 & 10.21 & 10.71 & 1.55 \\
\OURS, $K^{\mathrm{mem}}$, $\lambda=1$ & 9.67 & 9.82 & 10.12 & 10.63 & 1.55 \\
\OURS-Lite, $K^{\mathrm{real}}$, $\lambda=0.5$ & 8.89 & 9.04 & 9.34 & 9.84 & 1.55 \\
\bottomrule
\end{tabular}
\end{table*}
\end{revblock}

\subsection{Stage Profiling}

Exploratory profiling attributes approximately $51$--$52\%$ of the instrumented
time to the two decoder streams combined, $38$--$39\%$ to the forward-stage
regions, and about $10\%$ to reference postprocessing and seed construction.
The percentages are normalized by the sum of the instrumented regions; input
preparation and rendering postprocessing are outside that sum. The seed region
includes color correction, image operations, and device transfers.
This breakdown identifies reference decoding and seed construction as useful
targets for further optimization, particularly because the decoded reference
is subsequently downsampled to form the memory condition.

\section{Additional Experimental Details}
\label{app:additional_experimental_details}

\subsection{Hyperparameter Selection and Final Configurations}
\label{app:configurations}
We search over $K \in \{K^\mathrm{real},K^\mathrm{mem}\}$ and $\lambda \in \{0.15,0.25,0.35,0.5,1.0\}$, with the refinement round fixed to one. We selected the configuration by jointly considering reconstruction fidelity, perceptual quality, and temporal consistency, seeking a favorable overall trade-off. See Tab.~\ref{tab:config}. Under MSE distortion and the Wasserstein-2 perception metric, \citep{freirich2021theory} show that optimal estimators along the perception--distortion trade-off can be constructed as convex combinations of an MMSE estimator and a minimum-MSE estimator subject to perfect perceptual quality. This interpolation principle motivates blending real-conditioned and pseudo-clean-conditioned values to regulate restoration-derived feedback. The theorem concerns reconstruction estimators; our application operates on internal memory features.

\begin{table}[htbp]
\centering
\caption{Selection configurations across evaluation datasets.}
\label{tab:selection-config}
    \renewcommand{\arraystretch}{1}
    \setlength{\tabcolsep}{6pt}
    \begin{tabular}{l l c c}
    \toprule
    \textbf{Evaluation dataset} &  \textbf{Key source} & \textbf{$\lambda$} & \textbf{Refinement rounds} \\
    \midrule
    TAPE & $K^\mathrm{real}$ & 0.5 & 1 \\
    BSCV & $K^\mathrm{mem}$ & 0.15 & 1 \\
    BSD & $K^\mathrm{mem}$ & 0.15 & 1 \\
    AbsoluteDegradation (synthetic) & $K^\mathrm{mem}$ & 0.15 & 1 \\
    AbsoluteDegradation (real) & $K^\mathrm{real}$ & 1.0 & 1 \\
    SRWOV/real & $K^\mathrm{mem}$ & 1.0 & 1 \\
    \bottomrule
    \end{tabular}
\label{tab:config}
\end{table}

\begin{revblock}
\paragraph{How $\lambda$ is chosen.}
\OURS writes a mixed value into memory, $V=(1-\lambda)V^{r}+\lambda V^{m}$ (Eq.~\ref{eq:kv_routing}), where $V^{r}$ comes from the original input and $V^{m}$ from the pseudo-clean draft. $\lambda$ is therefore the share of the cached content that is replaced by the draft, and this share should follow the severity of the corruption. Writing $\rho\in[0,1]$ for the severity, i.e., how much of the content entering the cache is expected to be corrupted, we use $\lambda=g(\rho)$ with $g$ non-decreasing, $g(0)=0$ and $g(1)=1$; the simplest reading is $\lambda\approx\rho$: replace as much of the memory as is corrupted. When the corruption is mild or local, most of the cached content from the original input is reliable, and a small $\lambda$ keeps it and preserves fidelity. When the corruption is heavy, the cached content is mostly unreliable, and a large $\lambda$ is needed to keep it out of memory. $\rho$ is a coarse property of a benchmark and is not estimated per video, so in practice $\lambda$ is taken at the level that matches the benchmark. On BSD, BSCV and AbsoluteDegradation (synthetic), the corruption affects part of the content, and $\lambda=0.15$. On TAPE, dropout, mistracking and scan-line flicker damage whole frames in large numbers, and $\lambda=0.5$. AbsoluteDegradation (real) and SRWOV/real are real old films with heavy, persistent degradation, and $\lambda=1$.

\paragraph{How the key source is chosen.}
The key decides which memory entries a query attends to. Memory keys are the default, since keys from the draft are not misled by the corruption. Real keys are preferred when the draft itself is less reliable in structure, as on TAPE, where the corruption is sampled independently for each frame; keys from the original input then keep the attention correspondence consistent with what the rendering pass sees.

\paragraph{Tuning videos.}
TAPE, BSD and BSCV provide official splits. Their configurations were selected on the training split of TAPE, the validation split of BSD and the training split of BSCV. AbsoluteDegradation (synthetic), AbsoluteDegradation (real) and SRWOV/real have no official split, and no separate tuning set was held out for them.

\paragraph{One configuration for all benchmarks.}
To test whether \OURS depends on benchmark-specific tuning, we also evaluate a single benchmark-independent configuration, $K^{\mathrm{mem}}$ with $\lambda=0.15$, on all benchmarks without any adjustment. For BSD, BSCV and AbsoluteDegradation (synthetic), this is the configuration of Tab.~\ref{tab:config}, so their results are those of Tab.~\ref{tab:main_results_final}. Tab.~\ref{tab:single-config} reports the remaining three benchmarks; its TAPE rows are computed on the official test split.

The single configuration is a conservative, fidelity-preserving operating point. On TAPE it stays close to FlashVSR. On the two real old-film benchmarks it improves all no-reference quality scores. These gains are smaller than those of the benchmark-specific configurations in Tab.~\ref{tab:main_results_final}, which is consistent with the principle above: the heavier corruption of these three benchmarks calls for a larger $\lambda$ than $0.15$. The benchmark-specific settings remain available when the degradation level is known. A larger $\lambda$, up to $1$, is an option when perceptual quality is the priority and some risk of hallucinated detail is acceptable, as in old-film restoration.

\begin{table}[htbp]
\centering
\color{revcolor}
\caption{\rev{A single configuration ($K^{\mathrm{mem}}$, $\lambda=0.15$, one refinement round) on the benchmarks whose configuration in Tab.~\ref{tab:config} differs from it. TAPE uses the official test split. Best results are in bold.}}
\label{tab:single-config}
    \footnotesize
    \renewcommand{\arraystretch}{1}
    \setlength{\tabcolsep}{4pt}
    \resizebox{\textwidth}{!}{%
    \begin{tabular}{l l *{10}{c}}
    \toprule
    Dataset & Method & PSNR$\uparrow$ & SSIM$\uparrow$ & LPIPS$\downarrow$ & NIQE$\downarrow$ & MUSIQ$\uparrow$ & CLIP-IQA$\uparrow$ & DOVER$\uparrow$ & FasterVQA$\uparrow$ & $E_\text{warp}$$\downarrow$ & tOF$\downarrow$ \\
    \midrule
    TAPE & FlashVSR & \textbf{20.88} & \textbf{0.7175} & \textbf{0.2429} & 4.805 & 69.77 & 0.5731 & 8.94 & 0.8020 & 2.801 & \textbf{1.529} \\
    TAPE & \OURS & 20.82 & 0.7137 & 0.2472 & \textbf{4.732} & \textbf{69.81} & \textbf{0.5794} & \textbf{8.98} & \textbf{0.8028} & \textbf{2.646} & 1.725 \\
    \midrule
    SRWOV/real & FlashVSR & -- & -- & -- & 5.000 & 63.15 & 0.6503 & 1.38 & 0.5544 & -- & -- \\
    SRWOV/real & \OURS & -- & -- & -- & \textbf{4.929} & \textbf{63.69} & \textbf{0.6589} & \textbf{1.47} & \textbf{0.5568} & -- & -- \\
    \midrule
    AbsDeg-real & FlashVSR & -- & -- & -- & 3.275 & 59.83 & 0.5391 & $-2.09$ & 0.6382 & -- & -- \\
    AbsDeg-real & \OURS & -- & -- & -- & \textbf{3.205} & \textbf{60.85} & \textbf{0.5669} & $\mathbf{-1.83}$ & \textbf{0.6457} & -- & -- \\
    \bottomrule
    \end{tabular}%
    }
\end{table}
\end{revblock}

\subsection{Benchmark Construction and Evaluation Preprocessing}
\label{app:benchmarks}

We evaluate on TAPE, BSCV, BSD, AbsoluteDegradation, and SRWOV/real. TAPE, BSCV, AbsoluteDegradation (synthetic), and BSD provide ground-truth (GT) references, whereas AbsoluteDegradation (real) and SRWOV/real do not. Below, we describe the original construction of each benchmark and the data selection and preprocessing used in our experiments.

\paragraph{TAPE.}
TAPE~\citep{agnolucci2024tape} is constructed from 4K video clips of the ``Venice'' scene in the Harmonic free demo footage dataset. The authors generate degraded videos through a synthetic degradation pipeline implemented in Adobe After Effects, covering five degradation types: (i) undersaturation, (ii) tape noise, (iii) tape dropout, (iv) tape mistracking / VHS edge waving, and (v) chroma loss / scanline flickering. These degradations are distributed over time according to independent, per-frame random sampling of artifact combination, spatial position, and intensity, so that no temporal consistency is enforced across consecutive frames, mimicking the abrupt frame-to-frame variation observed in real archival footage. The corresponding GT videos are the original clean frames prior to synthetic degradation. \rev{We use 40 of the 41 clips in the official training and test splits: clip 037 (13 frames) is excluded because it falls below the 25-frame minimum required to fill the first streaming step.} The evaluated clips contain 26{,}392 frames in total at a source resolution of $512\times512$. 

\paragraph{BSCV.}
BSCV~\citep{liu2023bscv} is constructed from real H.264 bitstream corruption rather than manually designed error masks. The authors first encode source video clips (sampled from YouTube-VOS and DAVIS) into H.264 bitstreams using a closed-GOP configuration with a GOP size of 16 frames. They generate degraded videos through a three-parameter corruption model $(P, L, S)$ that randomly removes segments of the frame-data NALUs in the bitstream. The corrupted bitstream is then parsed by a standard H.264 decoder to yield the final degraded video. This process naturally covers six degradation types: blocking artifacts, color artifacts, duplication artifacts, misalignment, texture loss, and trailing artifacts. These degradations are distributed over time according to the GOP structure and H.264's inter-frame prediction dependencies: since a decoding error in one frame propagates to subsequent frames that reference it until the next intra-refresh, corruption severity varies unpredictably and non-uniformly across a clip, rather than being independently sampled per frame. The corresponding GT videos are obtained by decoding the same source video from its original, corruption-free bitstream. \rev{We use 526 of the 661 clips from the official test split (\texttt{test\_144096}) of the $(1/16, 0.4, 4096)$ branch. BSCV provides no LR inputs, so we generate them by bicubic $\div4$ downsampling; we retain only clips whose native width and height are both divisible by 4, so that the LR frames correspond to the source frames at an exact $\times4$ ratio without rounding. The evaluated clips contain 73{,}426 frames.}

\paragraph{SRWOV/real.}
The real-world subset of SRWOV~\citep{mao2025mambaofr} consists of naturally degraded old film footage and therefore provides no ground-truth reference. To construct it, the authors collect old videos spanning diverse content categories and capturing periods, resulting in heterogeneous native resolutions and frame rates due to the variety of historical capturing devices. From each collected source video, multiple non-overlapping 5-second clips are extracted while avoiding excessive scene repetition, yielding 216 clips drawn from 55 distinct source videos, for a total of 29{,}256 frames. 

\paragraph{BSD.}
BSD~\citep{zhong2023bsd} is constructed from real, physically captured blurry/sharp video pairs, using a co-axial beam-splitter acquisition system with two synchronized, identically positioned cameras sharing a single objective lens to avoid inter-reflection and ensure precise spatial alignment. This process covers a single degradation type, i.e., real camera motion blur, at three blur-intensity configurations defined by (sharp exposure time, blurry exposure time) pairs: 1ms--8ms, 2ms--16ms, and 3ms--24ms. Since the blur arises from real camera and/or object motion captured live, its temporal and spatial pattern is naturally determined by scene content rather than by any explicit randomization scheme. The corresponding GT videos are captured simultaneously by the co-located camera C2. We use all 60 official test clips (20 clips $\times$ 3 blur-intensity settings). The evaluated clips contain 9{,}000 frames in total (3{,}000 frames per setting $\times$ 3 settings) at a source resolution of $640\times480$.

\paragraph{AbsoluteDegradation.} We evaluate on two subsets of AbsoluteDegradation~\citep{jastrzkebski2026absolutedegradation}: a real-world subset and a synthetic subset. The real subset consists of naturally degraded archival footage curated from 30 public-domain films (1896--1918) held by the Library of Congress, split into single-scene clips via automatic scene detection followed by manual curation; we use the compact evaluation variant, comprising 13{,}252 frames, which provides no ground truth. The synthetic subset is constructed by degrading the complete REDS sharp validation split (30 clips, 100 frames each, 3{,}000 frames total) with a six-stage, physics-inspired synthesis pipeline that composes seven analog artifact families (optical blur, film grain, scratches, dust/texture overlays, negative-film distortions, camera gate-weave, and compression/photometric shifts) under a three-tier severity curriculum (LIGHT/MEDIUM/HEAVY), with degradation parameters sampled per clip and held temporally coherent across frames; the corresponding clean REDS frames serve as pixel-aligned ground truth by construction.

\begin{figure}[t]
  \centering
  \setlength{\tabcolsep}{1pt}
  \renewcommand{\arraystretch}{0.8}
  \begin{tabular}{ccc}
    \includegraphics[width=0.32\linewidth]{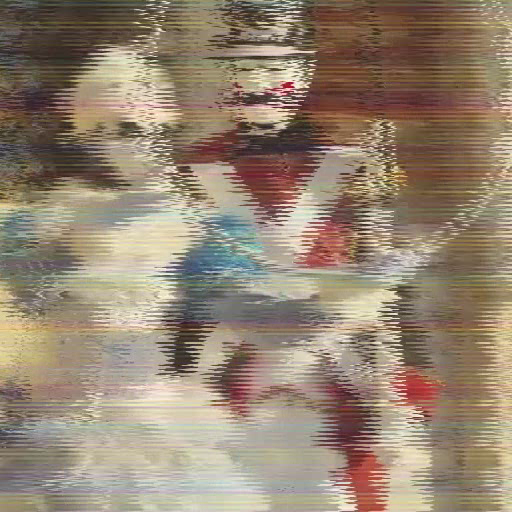} &
    \includegraphics[width=0.32\linewidth]{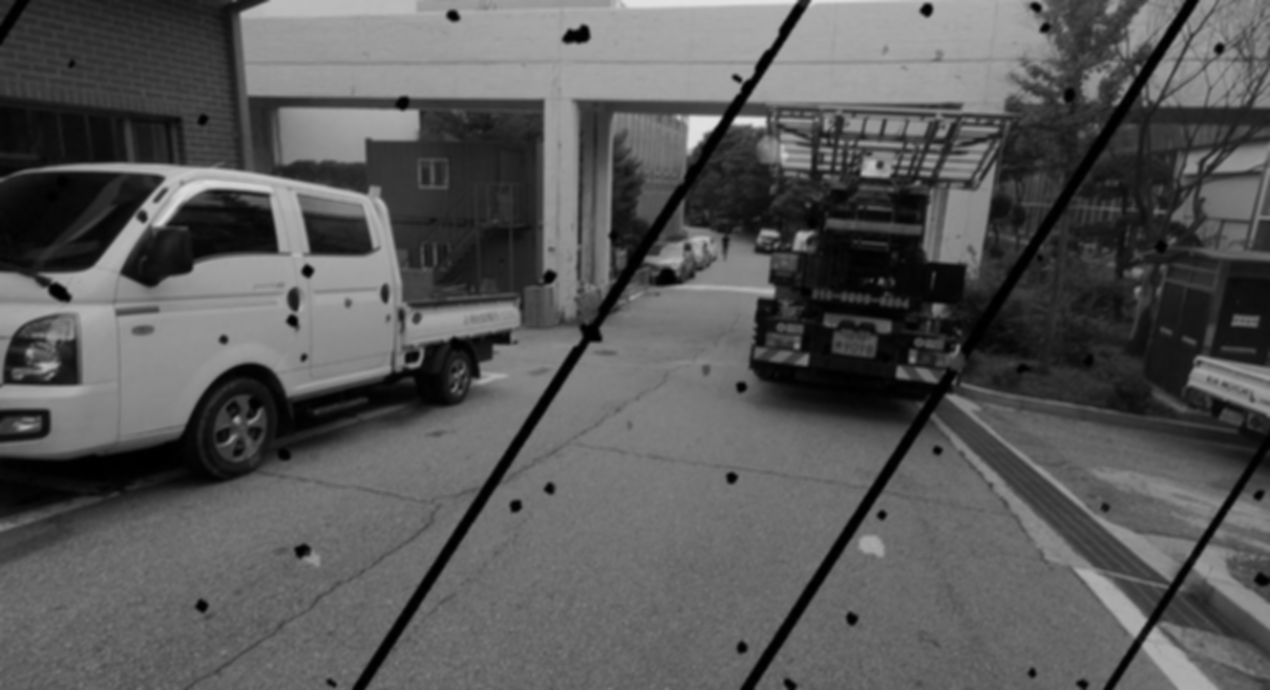} &
    \includegraphics[width=0.32\linewidth]{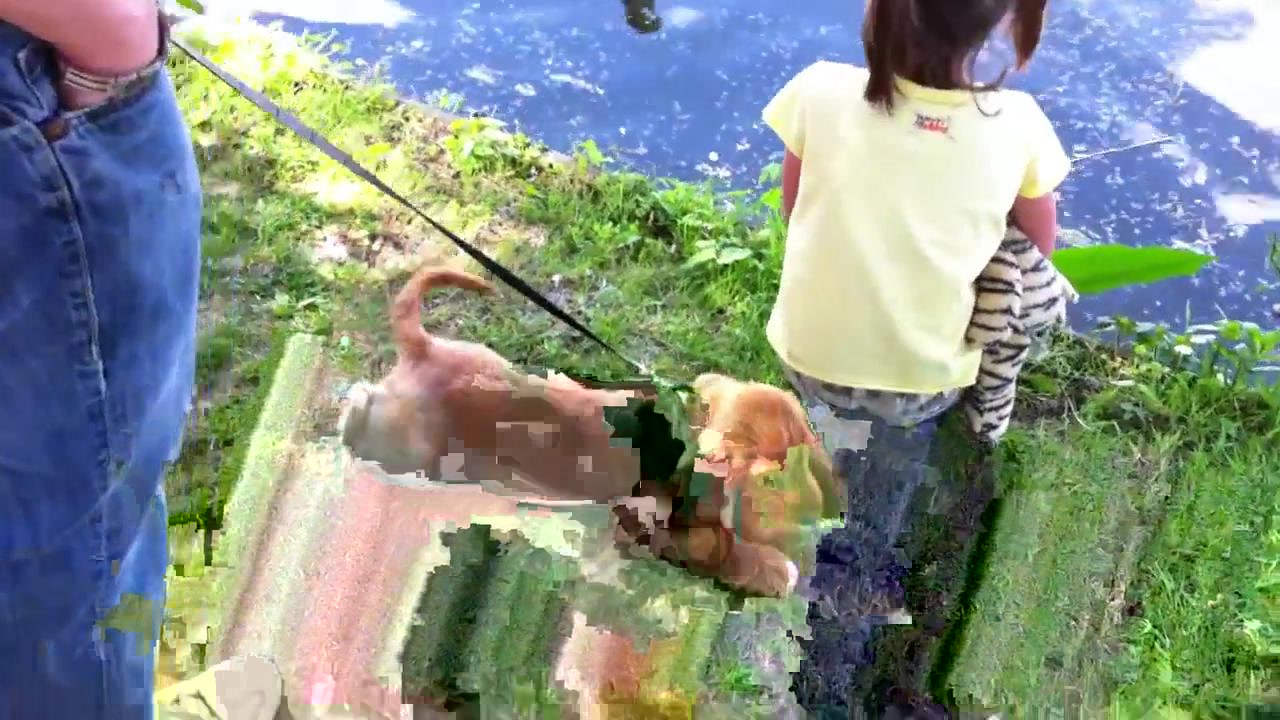} \\
    \small TAPE & \small AbsDeg-syn & \small BSCV \\[3pt]
    \includegraphics[width=0.32\linewidth]{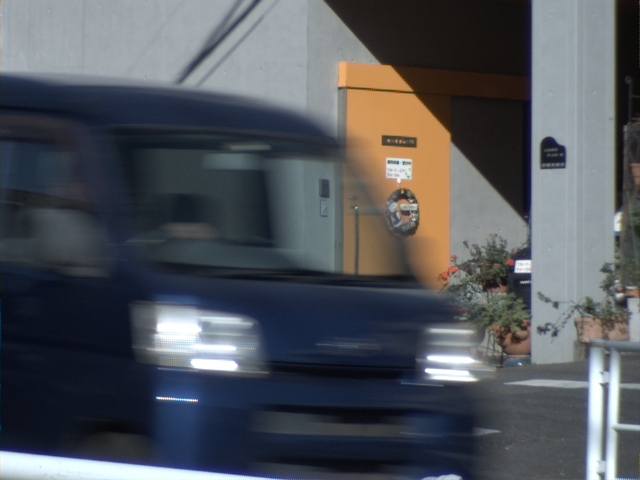} &
    \includegraphics[width=0.32\linewidth]{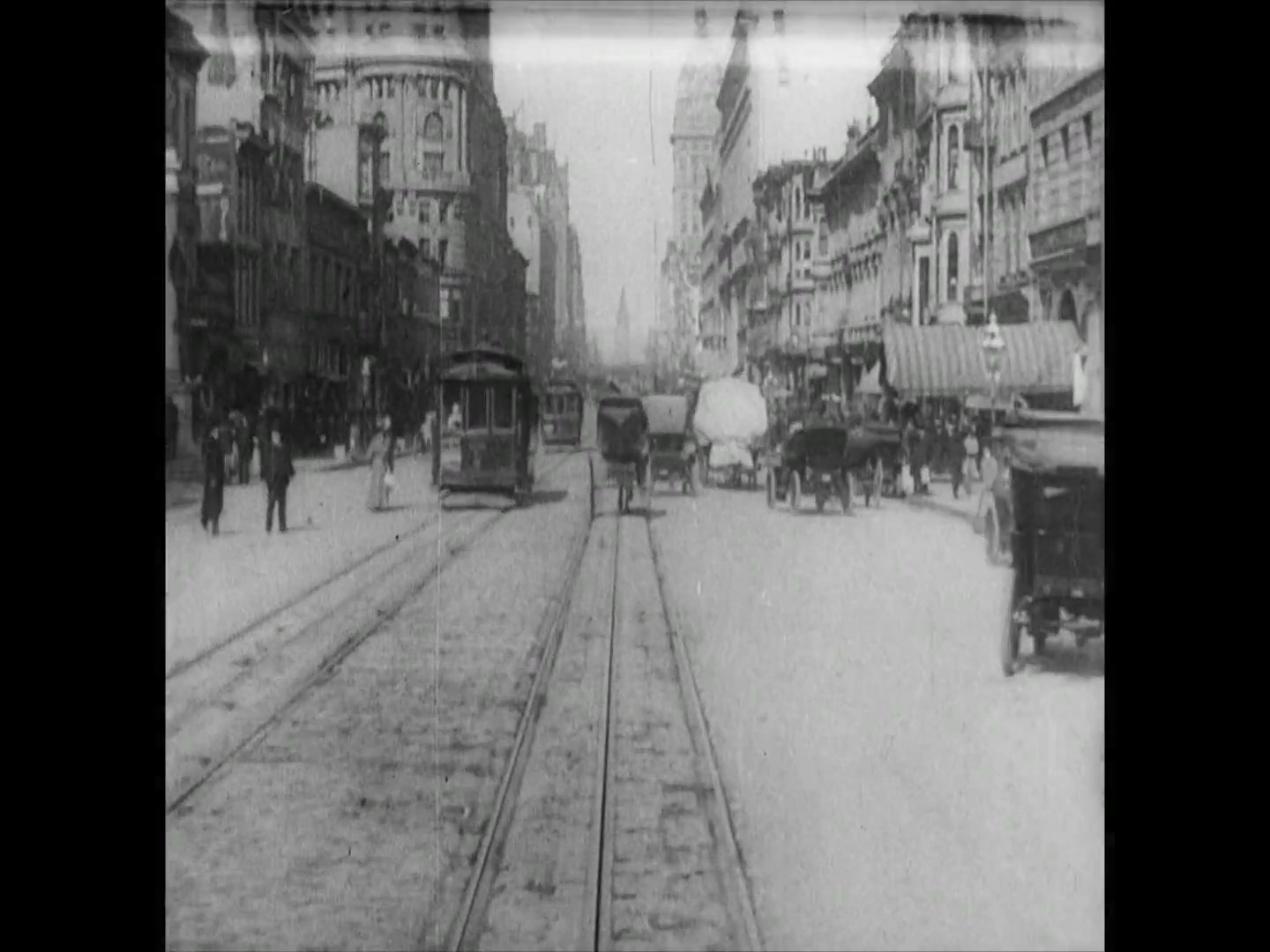} &
    \includegraphics[width=0.32\linewidth]{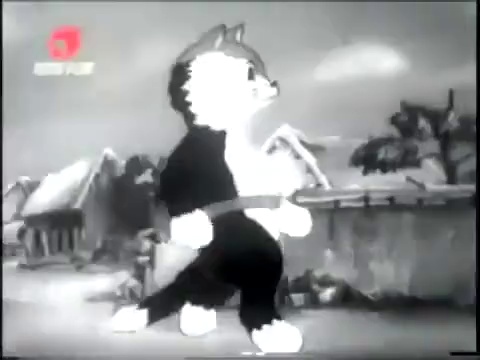} \\
    \small BSD & \small AbsDeg-real & \small SRWOV/real \\
  \end{tabular}
  \caption{\textbf{Representative degraded inputs from the evaluated benchmarks.} Top row: synthetically generated degradations, including analog-tape artifacts (TAPE), physics-inspired film artifacts (AbsoluteDegradation-syn), and H.264 bitstream corruption (BSCV). Bottom row: real-world captured degradations, including camera motion blur (BSD, 3ms--24ms setting) and naturally aged archival films (AbsoluteDegradation-real, SRWOV/real). Frames are selected to illustrate typical severe cases.}
  \label{fig:benchmark_examples}
\end{figure}

Fig.~\ref{fig:benchmark_examples} shows representative degraded frames from each benchmark, grouped into synthetically generated (top) and real-world captured (bottom) degradations.
Together, they cover analog-tape artifacts, codec-level bitstream corruption, physical motion blur, and naturally aged archival film. In many cases, local content is severely corrupted or entirely missing, e.g., tape dropout in TAPE, lost macroblocks in BSCV, and scratches and dust
in archival footage, making these benchmarks a stringent test of restoration robustness.

\begin{revblock}
\subsection{Comparison with a Shortened Cache and an Additional Restoration Pass}
\label{app:additional_baselines}

We compare against two simple alternatives to changing what is written into memory. (i) \emph{Shortened cache.} FlashVSR keeps 3 cache units by default, about 24 frames; we run it with 2 units (about 16 frames) and 1 unit (about 8 frames). (ii) \emph{Additional restoration pass.} We re-run the backbone on the re-degraded first-pass output $\tilde{x}$, with the default cache. We do not include a cleared cache: FlashVSR cannot run with an empty cache after its first step, and clearing the cache at the right moment requires knowing when the corruption ends, which is not available at inference. The 1-unit cache is the closest setting that can be run.

Tab.~\ref{tab:cache-baselines} reports the four benchmarks with ground truth. All rows are FlashVSR variants measured in one environment with the same noise seed. TAPE uses the official test split and BSCV a random sample of 100 of the 526 evaluated clips, so these two benchmarks are not directly comparable with Tab.~\ref{tab:main_results_final}.

\begin{table}[htbp]
\centering
\color{revcolor}
\caption{\rev{FlashVSR with a shortened cache and with an additional restoration pass.}}
\label{tab:cache-baselines}
    \footnotesize
    \renewcommand{\arraystretch}{1}
    \setlength{\tabcolsep}{4pt}
    \resizebox{\textwidth}{!}{%
    \begin{tabular}{l l *{10}{c}}
    \toprule
    Dataset & Baseline & PSNR$\uparrow$ & SSIM$\uparrow$ & LPIPS$\downarrow$ & NIQE$\downarrow$ & MUSIQ$\uparrow$ & CLIP-IQA$\uparrow$ & DOVER$\uparrow$ & FasterVQA$\uparrow$ & $E_\text{warp}$$\downarrow$ & tOF$\downarrow$ \\
    \midrule
    TAPE & FlashVSR, 3 units (default) & 20.88 & 0.7175 & 0.2429 & 4.805 & 69.77 & 0.5731 & 8.94 & 0.8020 & 2.801 & 1.529 \\
    TAPE & FlashVSR, 2 units & 20.91 & 0.7189 & 0.2412 & 4.794 & 69.72 & 0.5741 & 9.02 & 0.8040 & 2.530 & 1.438 \\
    TAPE & FlashVSR, 1 unit & 20.93 & 0.7185 & 0.2425 & 4.803 & 69.59 & 0.5751 & 8.95 & 0.8061 & 2.420 & 1.344 \\
    TAPE & Additional pass & 19.36 & 0.6717 & 0.2960 & 4.722 & 71.59 & 0.5720 & 8.84 & 0.7994 & 3.566 & 1.662 \\
    \midrule
    BSD & FlashVSR, 3 units (default) & 21.63 & 0.6551 & 0.3285 & 4.938 & 56.97 & 0.3811 & 1.74 & 0.6207 & 7.460 & 9.035 \\
    BSD & FlashVSR, 2 units & 21.64 & 0.6555 & 0.3294 & 4.962 & 56.90 & 0.3799 & 1.77 & 0.6214 & 7.355 & 9.137 \\
    BSD & FlashVSR, 1 unit & 21.64 & 0.6547 & 0.3317 & 4.978 & 56.80 & 0.3787 & 1.79 & 0.6231 & 7.265 & 9.413 \\
    BSD & Additional pass & 19.57 & 0.5918 & 0.3728 & 4.934 & 60.46 & 0.4078 & 2.09 & 0.6228 & 11.113 & 12.204 \\
    \midrule
    AbsDeg-syn & FlashVSR, 3 units (default) & 17.72 & 0.4772 & 0.3622 & 3.108 & 60.73 & 0.4495 & $-1.04$ & 0.5565 & 20.873 & 4.846 \\
    AbsDeg-syn & FlashVSR, 2 units & 17.75 & 0.4769 & 0.3602 & 3.102 & 61.02 & 0.4555 & $-0.95$ & 0.5595 & 20.618 & 4.807 \\
    AbsDeg-syn & FlashVSR, 1 unit & 17.80 & 0.4758 & 0.3598 & 3.118 & 61.03 & 0.4612 & $-1.02$ & 0.5618 & 20.255 & 4.815 \\
    AbsDeg-syn & Additional pass & 16.67 & 0.4353 & 0.3956 & 3.115 & 61.63 & 0.4570 & $-0.10$ & 0.5582 & 23.871 & 5.807 \\
    \midrule
    BSCV (100 clips) & FlashVSR, 3 units (default) & 22.83 & 0.6880 & 0.3125 & 3.577 & 66.97 & 0.5607 & 10.50 & 0.8399 & 4.742 & 3.097 \\
    BSCV (100 clips) & FlashVSR, 2 units & 22.85 & 0.6880 & 0.3138 & 3.583 & 67.08 & 0.5631 & 10.50 & 0.8404 & 4.688 & 3.048 \\
    BSCV (100 clips) & FlashVSR, 1 unit & 22.86 & 0.6872 & 0.3160 & 3.567 & 67.16 & 0.5672 & 10.43 & 0.8413 & 4.652 & 3.029 \\
    BSCV (100 clips) & Additional pass & 20.67 & 0.6167 & 0.3766 & 3.401 & 68.46 & 0.5764 & 10.98 & 0.8379 & 6.414 & 4.034 \\
    \bottomrule
    \end{tabular}%
    }
\end{table}

\paragraph{Shortening the cache changes very little.}
Relative to the default, PSNR moves by at most $0.08$\,dB, SSIM by at most $0.0014$, LPIPS by at most $0.0035$ and MUSIQ by at most $0.30$. $E_\text{warp}$ decreases slightly, by $2\%$ to $14\%$ with one unit. Cutting the temporal context to a third therefore does not remove the effect of corrupted history: whatever is in the cache, long or short, was still written from corrupted inputs. \OURS addresses a different factor, the content written into memory, and leaves the cache length unchanged.

\paragraph{An additional pass trades fidelity for perceptual scores.}
It raises MUSIQ by $0.90$ to $3.49$, but lowers PSNR by $1.05$ to $2.16$\,dB and raises $E_\text{warp}$ by $14\%$ to $49\%$. The second pass restores from the first-pass output, so details the first pass lost or hallucinated are treated as observations and carried into the result. \OURS uses the first-pass output only to decide what is written into memory and still renders every frame from the original input; Appendix~\ref{app:render_input} isolates this difference.

\subsection{Contribution of the Rendering Input}
\label{app:render_input}

\OURS renders from the original input and uses the draft $\tilde{x}$ only for memory writing (Sec.~\ref{sec:decoupling}). To isolate the contribution of the rendering input, we compare two variants that use $K^{\mathrm{mem}}$ and $\lambda=1$, the same noise seed, an empty initial cache, the same draft $\tilde{x}$ and the default cache length. With these settings the two variants write identical cache contents at every step, so the rendering input is the only difference. \emph{Draft rendering} uses $\tilde{x}$ for both rendering and memory writing, which is equivalent to running the backbone a second time on $\tilde{x}$, i.e., the additional restoration pass of Tab.~\ref{tab:cache-baselines}. \emph{\OURS} renders the original input and uses $\tilde{x}$ only for memory writing. The data are those of Tab.~\ref{tab:cache-baselines}.

\begin{table}[htbp]
\centering
\color{revcolor}
\caption{\rev{Rendering from the draft $\tilde{x}$ versus from the original input, with identical memory writing ($K^{\mathrm{mem}}$, $\lambda=1$). Best results are in bold.}}
\label{tab:render-input}
    \footnotesize
    \renewcommand{\arraystretch}{1}
    \setlength{\tabcolsep}{4pt}
    \resizebox{\textwidth}{!}{%
    \begin{tabular}{l l *{10}{c}}
    \toprule
    Dataset & Rendering input & PSNR$\uparrow$ & SSIM$\uparrow$ & LPIPS$\downarrow$ & NIQE$\downarrow$ & MUSIQ$\uparrow$ & CLIP-IQA$\uparrow$ & DOVER$\uparrow$ & FasterVQA$\uparrow$ & $E_\text{warp}$$\downarrow$ & tOF$\downarrow$ \\
    \midrule
    TAPE & Draft $\tilde{x}$ & 19.36 & 0.6717 & 0.2960 & 4.722 & \textbf{71.59} & \textbf{0.5720} & 8.84 & 0.7994 & 3.566 & 1.662 \\
    TAPE & Original (\OURS) & \textbf{20.01} & \textbf{0.6806} & \textbf{0.2875} & \textbf{4.699} & 71.05 & 0.5676 & \textbf{9.07} & 0.7994 & \textbf{3.493} & \textbf{1.401} \\
    \midrule
    BSD & Draft $\tilde{x}$ & 19.57 & 0.5918 & 0.3728 & \textbf{4.934} & \textbf{60.46} & \textbf{0.4078} & 2.09 & \textbf{0.6228} & 11.113 & 12.204 \\
    BSD & Original (\OURS) & \textbf{21.29} & \textbf{0.6401} & \textbf{0.3443} & 4.982 & 57.67 & 0.3938 & 2.09 & 0.6173 & \textbf{7.808} & \textbf{9.805} \\
    \midrule
    AbsDeg-syn & Draft $\tilde{x}$ & 16.67 & 0.4353 & 0.3956 & 3.115 & \textbf{61.63} & 0.4570 & $\mathbf{-0.10}$ & 0.5582 & 23.871 & 5.807 \\
    AbsDeg-syn & Original (\OURS) & \textbf{17.60} & \textbf{0.4684} & \textbf{0.3737} & \textbf{3.101} & 61.38 & \textbf{0.4594} & $-0.12$ & \textbf{0.5721} & \textbf{21.311} & \textbf{5.059} \\
    \midrule
    BSCV (100 clips) & Draft $\tilde{x}$ & 20.67 & 0.6167 & 0.3766 & \textbf{3.401} & \textbf{68.46} & \textbf{0.5764} & 10.98 & 0.8379 & 6.414 & 4.034 \\
    BSCV (100 clips) & Original (\OURS) & \textbf{22.13} & \textbf{0.6556} & \textbf{0.3458} & 3.479 & 67.58 & 0.5729 & \textbf{10.99} & \textbf{0.8386} & \textbf{5.126} & \textbf{3.353} \\
    \bottomrule
    \end{tabular}%
    }
\end{table}

The two variants do not give similar results (Tab.~\ref{tab:render-input}). Retaining the original rendering input is better on PSNR, SSIM and LPIPS on all four benchmarks. It also improves temporal consistency: on BSD, AbsoluteDegradation (synthetic) and BSCV, it lowers $E_\text{warp}$ by $30\%$, $11\%$ and $20\%$, and tOF by $20\%$, $13\%$ and $17\%$. On the no-reference metrics NIQE, CLIP-IQA, DOVER and FasterVQA the two variants are close, with neither consistently ahead. Draft rendering therefore produces outputs that a per-frame quality predictor rates slightly higher but that are further from the ground truth, which is the usual signature of added generated detail.

\paragraph{Why retaining the original input helps.}
It keeps first-pass errors from being compounded. The draft $\tilde{x}$ is a re-degraded copy of a first restoration. Whatever the first pass removed or hallucinated is already fixed in $\tilde{x}$, and no information about the true scene can be added to it afterwards. When $\tilde{x}$ is also the rendering input, the second pass treats these errors as observations and restores on top of them, so first-pass errors are carried into the output and compounded. This matches the consistent drop in PSNR, SSIM and LPIPS. \OURS gives the draft a narrower role. The draft only decides what is written into memory, where it keeps corrupted content out of the cache, while every output frame remains conditioned on the actual observation. The output therefore stays anchored to the measured content, and the draft's errors can reach it only indirectly, as temporal context, and not as the signal being restored.
\end{revblock}

\section{Convergence and Optimality of the Relaxation Schedules}
\label{app:relaxation}

\begin{revblock}
\rev{This appendix makes precise the claim of Sec.~\ref{sec:relaxation}: for the draft-anchored operator $\mathcal{M}_D$ defined below, the online and offline schedules solve the same self-consistency equation, this equation has a unique solution $Y^\star_D$ that both schedules reach, and $Y^\star_D$ is nonetheless the wrong target to run to convergence. Throughout, we fix a realization $\{\bm z_t\}$ of the per-step noise and treat $M$, $\Phi$, $\downarrow_4$ as deterministic given this realization, so that the only remaining degree of freedom across schedules is what trajectory the memory path is seeded with. We use the zero-based step and frame indices of Appendix~\ref{app:streaming}: $Y=(y_0,\dots,y_{T-1})$, the output $y_t$ of step $t$ occupies the frames $J_t$, and the memory pass of step $s$ reads the seed frames $I_s$.}

\paragraph{The draft-anchored operator.}
The backbone's input window leads its output by four frames, so the last four frames of $I_s$, namely $8s+21,\dots,8s+24$, belong to $J_{s+1}$. A recursive schedule must specify where these frames come from. Let $O=\bigcup_{s\ge0}\{8s+21,\dots,8s+24\}$ be the frames read by the memory pass of step $s$ before the output of step $s+1$ exists. For a fixed draft trajectory $D$, define the seed $S_D(Y)$ frame-wise by
\begin{equation}
    S_D(Y)[f] \;=\;
    \begin{cases}
        {\downarrow}_4\big(D[f]\big), & f\in O,\\
        {\downarrow}_4\big(Y[f]\big), & \text{otherwise},
    \end{cases}
    \label{eq:draft-anchored}
\end{equation}
and let $\mathcal{M}_D(Y)$ be the trajectory rendered with memory seeded by $S_D(Y)$. Step $t$ reads memory written by the steps $s<t$, which is seeded only through frame $8t+16$, and every such frame outside $O$ is at most $8t+12$ and lies in $J_0\cup\dots\cup J_{t-1}$. Hence $(\mathcal{M}_D(Y))_t$ depends on $Y$ only through $y_0,\dots,y_{t-1}$: there are maps $G_t$ with
\begin{equation}
    \big(\mathcal{M}_D(Y)\big)_t \;=\; G_t\big(y_0,\dots,y_{t-1}\big),\qquad 0\le t\le T-1,
    \label{eq:lower-triangular}
\end{equation}
where $G_0$ is a constant, since step $0$ starts from an empty cache. $\mathcal{M}_D$ is thus strictly lower-triangular. With $D=Y^{(0)}$ we have $S_D(Y^{(0)})={\downarrow}_4(Y^{(0)})$ on every frame, so $\mathcal{M}_D(Y^{(0)})=Y^{(1)}$, and $\mathrm{it}_1$ is the first iterate of $\mathcal{M}_D$.

The unmodified operator $\mathcal{M}$, which takes all seed frames from $Y$, is not lower-triangular: step $t$ also reads frames $8t+13,\dots,8t+16$ of its own output. The results below therefore apply to $\mathcal{M}_D$ and not to $\mathcal{M}$.

\subsection{The causal fixed point is unique and is reached in finitely many rounds}

\begin{lemma}[Well-posedness]
\label{lem:unique-fp}
There is exactly one trajectory $Y^\star_D=(y_0^\star,\dots,y_{T-1}^\star)$ with
$Y^\star_D=\mathcal{M}_D(Y^\star_D)$, given by the forward recursion
\begin{equation}
    y_0^\star = G_0, \qquad
    y_t^\star = G_t\big(y_0^\star,\dots,y_{t-1}^\star\big)\ \ (t\ge1),
\end{equation}
using already-determined $y_s^\star$, $s<t$.
\end{lemma}
\begin{proof}
By Eq.~\ref{eq:lower-triangular}, the self-consistency equation $Y=\mathcal M_D(Y)$ is strictly lower-triangular in $t$: the $t$-th component of $\mathcal M_D(Y)$ never depends on $y_t,\dots,y_{T-1}$. Existence and uniqueness therefore follow by the same forward substitution used to solve a triangular linear system: $y_0$ is pinned down independently of the rest of $Y$; given $y_0,\dots,y_{t-1}$ pinned down, $y_t$ is immediately pinned down as well. No index is ever left underdetermined or overdetermined.
\end{proof}

\begin{proposition}[Finite Jacobi convergence]
\label{prop:finite-conv}
For any seed $Y^{(0)}$ and $Y^{(n)}=\mathcal M_D(Y^{(n-1)})$, $n=1,2,\dots$,
\begin{equation}
    y_t^{(n)} = y_t^\star \qquad \text{for every } n\ge t+1 .
\end{equation}
In particular $Y^{(T)}=Y^\star_D$ exactly, after at most $T$ rounds, regardless of the seed $Y^{(0)}$, the cache length $k$, or any regularity of $M$.
\end{proposition}
\begin{proof}
Induction on $t$. For $t=0$: $(\mathcal M_D(Y))_0=G_0$ for every $Y$; hence $y_0^{(n)}=y_0^\star$ for all $n\ge1$. Assume the claim for all $s<t$. For $n\ge t+1$ we have $n-1\ge t\ge s+1$ for every $s<t$, so by the inductive hypothesis $y_s^{(n-1)}=y_s^\star$ for all $s<t$. Substituting, $y_t^{(n)}=G_t(y_0^\star,\dots,y_{t-1}^\star)=y_t^\star$, which proves the claim for $t$.
\end{proof}

This is a stronger statement than a generic contraction argument: convergence is exact, in an a-priori known number of steps, and it needs no Lipschitz assumption on the denoiser $M$. This is a direct consequence of causality, exactly as a strictly-past dependency graph guarantees a well-defined, one-pass topological evaluation order. The cache length $k$ affects how much memory each step reads, but not this worst-case round count.

\subsection{Online single-pass is the offline fixed point}

\begin{proposition}[Schedule equivalence]
\label{prop:online-eq-offline}
Define the online trajectory $Y^{\mathrm{online}}$ by evaluating
$y_t^{\mathrm{online}} = G_t(y_0^{\mathrm{online}},\dots,y_{t-1}^{\mathrm{online}})$
sequentially for $t=0,\dots,T-1$: each memory pass takes its seed frames in $O$ from the draft $D$ and all others from already-decoded frames of the very same sweep. Then, for the shared noise realization $\{\bm z_t\}$,
\begin{equation}
    Y^{\mathrm{online}} = Y^\star_D .
\end{equation}
\end{proposition}
\begin{proof}
$Y^{\mathrm{online}}$ is computed by exactly the forward recursion of \Cref{lem:unique-fp}: sequential evaluation in increasing $t$, each step consuming only already-fixed earlier
outputs. By uniqueness (\Cref{lem:unique-fp}), $Y^{\mathrm{online}}=Y^\star_D$.
\end{proof}

\Cref{prop:finite-conv,prop:online-eq-offline} together show that, for $\mathcal{M}_D$, online (Gauss--Seidel) and offline-at-convergence (Jacobi, $\mathrm{it}_\infty$) are not two methods that happen to agree: they are the same trajectory computed two different ways. The fixed point $Y^\star_D$ depends on the draft $D$.
\end{revblock}

\subsection{Why the fixed point is the wrong operating point}
\label{app:relaxation-why-worst}

\rev{$Y^\star_D$ satisfies $Y^\star_D=\mathcal M_D(Y^\star_D)$} purely because the rendering and memory paths agree with each other; no term in this condition references the true clean video $y$. \rev{Under $\mathcal{M}_D$, half of the seed frames remain anchored to the draft, so the recursive chain re-enters real-LR-derived information at every step. The bias argument below is therefore qualitative: it describes the self-conditioned frames only, and we support it empirically. Unrolling the recursion of \Cref{lem:unique-fp} shows why the absence of grounding matters for these frames. The self-conditioned seed frames of step $t$ are not one hop from real-LR evidence: each is taken from an output $y_s^\star$ that was itself rendered with memory seeded in part by earlier regenerated, re-degraded outputs. By the time step $t$ is reached, this part of its memory has been synthesized and re-fed through $M$ up to $t$ times.} Any systematic bias of $M$ relative to the true posterior — the over-sharpening / added high-frequency detail that perceptually-trained restoration priors are known to exhibit relative to the MMSE-optimal reconstruction, or the over-saturation that distilled few-step video generators inherit from their distillation objective~\citep{chen2026data} — therefore has no mechanism to be corrected along this \rev{part of the} chain: each relay can only compound the bias in the same direction, since \rev{its self-conditioned input} is the model's own prior belief
about itself.

$Y^{(1)}=\mathrm{it}_1$ avoids this by construction: its memory is seeded once, directly, from $Y^{(0)}$, the vanilla trajectory computed from real-LR conditioning throughout (Eq.~\ref{eq:unrolled}). Every memory value it reads is therefore at most one such relay away from real-LR grounding, bounding how much self-reinforcing bias can accumulate before the pass that actually renders the output. Fig.~\ref{fig:relaxation-qualitative-corrupt} and Fig.~\ref{fig:ablation_rounds_and_hyperparameter} make this monotone degradation \rev{with further rounds} direct: fidelity to ground truth falls with each additional round \rev{(for $\mathcal{M}_D$, \Cref{prop:finite-conv} guarantees that the rounds converge, only not to a good place)}. Fig.~\ref{fig:relaxation-qualitative-corrupt} shows this pattern qualitatively at the recovery chunk $t^\star$ (Sec.~\ref{sec:formulation}): high-frequency detail is increasingly synthesized rather than recovered from $\mathrm{it}_2$ onward, and by $\mathrm{it}_3$ visibly diverges from the structure present.

We stress that this last argument, unlike \Cref{prop:finite-conv,prop:online-eq-offline}, is not a theorem. Establishing it rigorously would require a quantitative bias assumption on $M$ that we do not have independent access to. We therefore support it empirically rather than claim more than the causal structure gives us for free.

\section{The Perception-Distortion Tradeoff}

\begin{figure}[htbp]
    \centering
    \includegraphics[width=\linewidth]{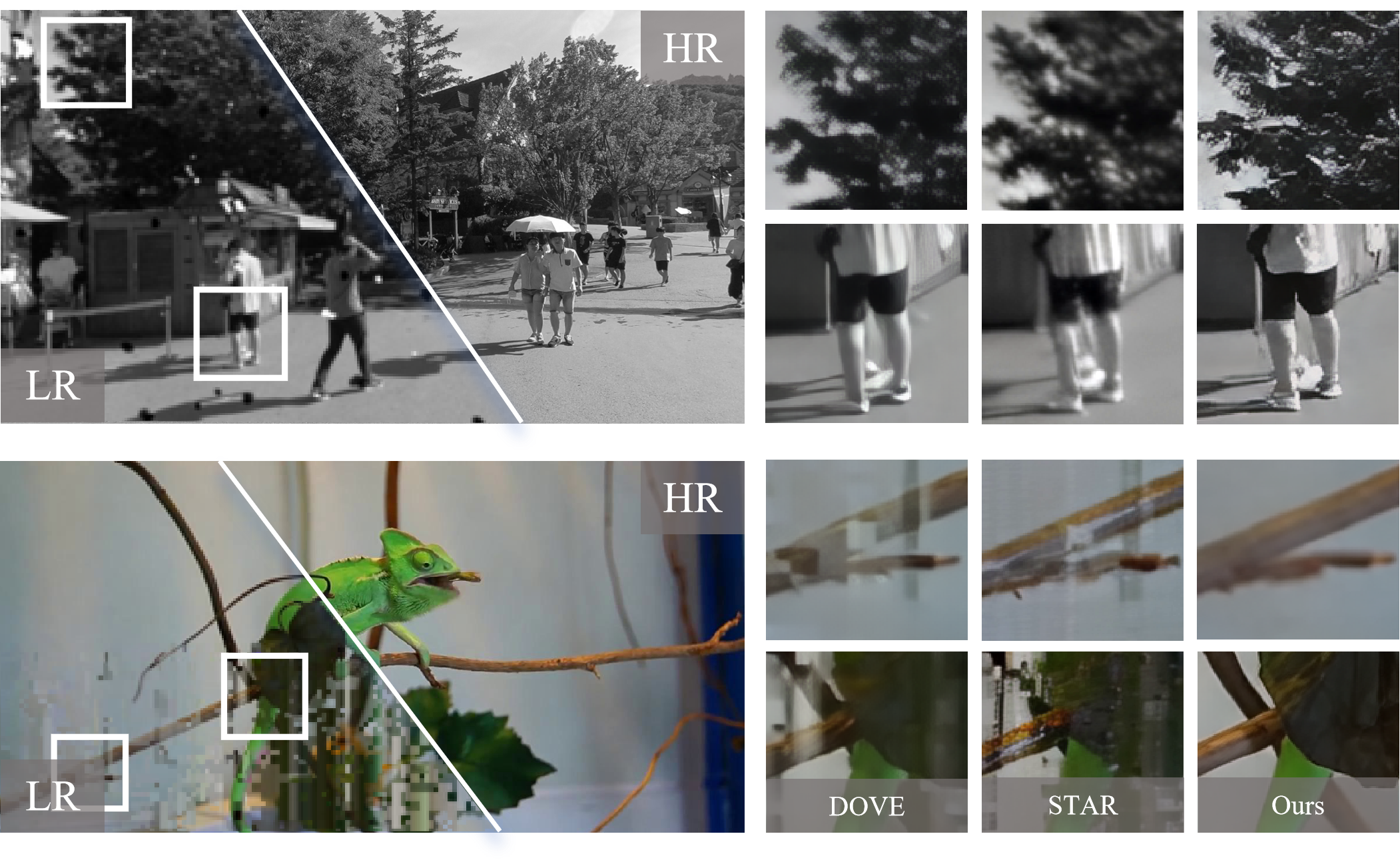}
    \caption{\textbf{Qualitative comparison illustrating the perception--distortion trade-off.} On both fine, unstructured texture and structured edges, DOVE and STAR, trained with an explicit emphasis on pixel-level distortion, over-smooth high-frequency
    detail, while \OURS recovers sharp silhouettes and well-defined contours. Despite the visibly higher perceptual fidelity of our results, DOVE and STAR still attain higher PSNR/SSIM on these benchmarks (Tab.~\ref{tab:main_results_final}): full-reference distortion metrics reward the
    smoother, lower-variance reconstruction over the perceptually faithful one.}
    \label{fig:perception_distortion}
\end{figure}

\textbf{Regression-oriented baselines are rewarded by full-reference metrics for being blurry.} Streaming VSR under real degradations is an ill-posed inverse problem: a given low-resolution observation is consistent with many plausible high-resolution completions. As established by \citep{blau2018tradeoff}, the distortion-optimal estimator under this uncertainty is the posterior mean, and averaging over a distribution of plausible high-frequency completions necessarily attenuates high-frequency content, i.e., the MMSE-optimal reconstruction is blurry by construction, not by failure. DOVE and STAR are trained with an explicit emphasis on pixel-level reconstruction objectives~\citep{chen2026dove, xie2025star}, which pushes their outputs toward this regression-to-the-mean regime. Their higher PSNR/SSIM in Tab.~\ref{tab:main_results_final} is therefore expected under the perception-distortion theory itself, rather than evidence of more faithful recovery of scene content: a method can score well on full-reference distortion precisely by suppressing the same high-frequency detail that no-reference perceptual metrics (MUSIQ~\citep{ke2021musiq}, CLIP-IQA~\citep{wang2023clipiqa}, DOVER~\citep{wu2023dover}) and human viewing reward. Fig.~\ref{fig:perception_distortion} illustrates this directly: the DOVE/STAR columns are visibly smoother than \OURS, particularly on fine texture and edges.

\textbf{Blur is a confound in optical-flow-based temporal metrics.} This same attenuation of high-frequency content also inflates $E_\text{warp}$~\citep{lai2018ewarp} and tOF~\citep{chu2020tof}.
Both metrics score temporal consistency by warping adjacent frames with an estimated optical flow field and measuring the residual discrepancy. Prior work on warping-based temporal-consistency metrics has noted that they
conflate genuine inconsistency with optical-flow estimation error, and that this estimation error is masked when the compared frames are blurred~\citep{qiu2024blazebvd}, with related concerns motivating corrected variants of the metric~\citep{guo2023toward, dai2022video}. A blurrier sequence removes exactly the high-frequency structure whose mismatch such metrics would otherwise register, and warping-residual metrics are correspondingly less sensitive to any given registration error when little high-frequency content remains to reveal the mismatch. In other words, $E_\text{warp}$/tOF partially measure how much high-frequency content there is left to be inconsistent, not only how consistent it is. Consequently, a method that regresses toward the posterior mean receives a temporal-consistency score that is partly an artifact of its own blur, rather than a genuine advantage in modeling temporal coherence. Read against this confound, \OURS's comparable-or-better $E_\text{warp}$/tOF in Tab.~\ref{tab:main_results_final} is a stronger result than the raw numbers suggest: it maintains competitive temporal stability while retaining high-frequency detail that would otherwise be penalized by these metrics,
rather than achieving it by discarding that detail.

Taken together, these two effects explain why full-reference fidelity and temporal-consistency metrics alone are insufficient to rank streaming VSR methods under the perception-distortion tradeoff.

\section{Results on Standard VSR Benchmarks}
\label{app:standard_bench}

\OURS is designed for inputs whose degradation is severe enough to corrupt the streaming memory. A natural question is whether it costs anything when the degradation is mild and well-modeled. We evaluate on four standard VSR benchmarks: REDS4, REDS30, SPMCS, and UDM10.

\paragraph{Setup.}
For REDS4 and REDS30 we use the official $\times4$ bicubic LR frames. For SPMCS
and UDM10 we use the LR frames distributed with each dataset. \OURS uses a single fixed configuration on all four datasets ($\lambda=0.15$, keys from the memory pass), with no per-dataset tuning. We report PSNR, SSIM, and LPIPS for fidelity, NIQE, MUSIQ, CLIP-IQA, FasterVQA, and the DOVER technical score for perceptual quality, $E_{\text{warp}}$, and tOF for temporal consistency. We omit the DOVER aesthetic score: SPMCS and UDM10 clips produce only 29 output frames, fewer than the 32 temporal fragments of DOVER's aesthetic branch, so its sampler degenerates to scoring the first frame only.

\paragraph{Results.}
Tab.~\ref{tab:standard_bench} shows that \OURS performs on par with or better than FlashVSR on most metrics across all four datasets. Together with the gains on corrupted inputs in Tab.~\ref{tab:main_results_final},
this shows that \OURS's benefit comes at no cost when the input is not corrupted.

\begin{table*}[t]
\centering
\caption{Comparison on standard VSR benchmarks with mild degradation.
$\uparrow$: higher is better; $\downarrow$: lower is better.}
\label{tab:standard_bench}
\scriptsize
\setlength{\tabcolsep}{4pt}
\renewcommand{\arraystretch}{1.15}
\begin{tabular}{@{}ll
    S[table-format=2.2]   %
    S[table-format=1.4]   %
    S[table-format=1.4]   %
    S[table-format=2.3]   %
    S[table-format=2.2]   %
    S[table-format=1.4]   %
    S[table-format=1.4]   %
    S[table-format=-1.3]  %
    S[table-format=1.3]   %
    S[table-format=2.3]   %
    @{}}
\toprule
\multirow{2}{*}{Dataset} & \multirow{2}{*}{Method}
  & \multicolumn{3}{c}{Fidelity}
  & \multicolumn{5}{c}{Perceptual}
  & \multicolumn{2}{c}{Temporal} \\
\cmidrule(lr){3-5} \cmidrule(lr){6-10} \cmidrule(l){11-12}
 & & {PSNR$\uparrow$} & {SSIM$\uparrow$} & {LPIPS$\downarrow$}
   & {NIQE$\downarrow$} & {MUSIQ$\uparrow$} & {CLIP-IQA$\uparrow$}
   & {FasterVQA$\uparrow$} & {DOVERtec$\uparrow$}
   & {tOF$\downarrow$} & {$E_{\text{warp}}\!\downarrow$} \\
\midrule
 & FlashVSR & 21.67 & 0.5932 & 0.2535 & 2.745 & 66.65 & 0.4057 & 0.7856 & -9.042 & 2.138 & 5.349 \\
\rowcolor{oursbg}
\cellcolor{white}\multirow{-2}{*}{REDS4}
 & \OURS & 21.69 & 0.5928 & 0.2549 & 2.737 & 66.86 & 0.4073 & 0.7855 & -8.9799 & 2.157 & 5.286 \\
\cmidrule{1-12}
 & FlashVSR & 21.59 & 0.5599 & 0.2599 & 2.691 & 65.23 & 0.4201 & 0.7481 & -9.1112 & 1.767 & 5.954 \\
\rowcolor{oursbg}
\cellcolor{white}\multirow{-2}{*}{REDS30}
 & \OURS & 21.59 & 0.5596 & 0.2615 & 2.693 & 65.36 & 0.4217 & 0.7493 & -9.1083 & 1.810 & 5.917 \\
\cmidrule{1-12}
 & FlashVSR & 21.26 & 0.5418 & 0.2767 & 3.395 & 71.61 & 0.5653 & 0.7845 & -6.357 & 0.289 & 0.651 \\
\rowcolor{oursbg}
\cellcolor{white}\multirow{-2}{*}{SPMCS}
 & \OURS & 21.27 & 0.5421 & 0.2767 & 3.394 & 71.62 & 0.5657 & 0.7846 & -6.357 & 0.288 & 0.652 \\
\cmidrule{1-12}
 & FlashVSR & 23.68 & 0.6966 & 0.2806 & 3.985 & 68.68 & 0.5553 & 0.8323 & -5.178 & 0.823 & 0.946 \\
\rowcolor{oursbg}
\cellcolor{white}\multirow{-2}{*}{UDM10}
 & \OURS & 23.70 & 0.6977 & 0.2808 & 3.9853 & 68.73 & 0.5577 & 0.8325 & -5.137 & 0.823 & 0.947 \\
\bottomrule
\end{tabular}
\end{table*}

\section{Scope of Applicability and Backbone Selection}
\label{app:scope}

\OURS{} is training-free: it does not modify weights, and instead intervenes on state that a backbone already maintains at inference time. Its applicability is therefore a structural property of the backbone rather than an empirical question, and we state the two conditions it relies on.

\textbf{Assumption A1 (managed streaming cache).} The backbone performs causal inference over an unbounded sequence with a KV cache whose contents must be managed at run time (evicted, rolled, or re-anchored) because the cache budget is smaller than the sequence.

\textbf{Assumption A2 (persistent LQ conditioning).} The degraded observation enters through a conditioning pathway that persists in attention (e.g.\ LQ-derived keys and values), rather than only as the initial state of the denoising trajectory.

A1 supplies the state our cache-level operator acts on; A2 supplies the measurement signal our re-weighting acts on. Without A1 there is no cache pressure for a training-free policy to resolve and the operator reduces to the identity; without A2 no LQ-derived tensor is exposed to act on. We
therefore scope our claims to streaming VSR systems satisfying both conditions. Table~\ref{tab:scope} places recent diffusion VSR systems in this design space.

\begin{table}[h]
\centering
\caption{Design space of recent diffusion VSR systems. Only systems
satisfying both A1 and A2 admit training-free cache-level intervention.}
\label{tab:scope}
\begin{tabular}{lcccc}
\toprule
Method & Sequence horizon & Cache management & LQ conditioning & In scope \\
\midrule
STAR / DOVE / SeedVR2 & chunked, bidirectional & --- & persistent & \xmark \\
InstantViR            & bounded (81 frames)    & ---                & initialisation only & \xmark \\
FlashVSR      & unbounded              & rolling            & persistent & \cmark \\
InfVSR$^\dagger$               & unbounded              & rolling            & persistent & \cmark \\
\bottomrule
\end{tabular}
\\[3pt]
{\footnotesize $^\dagger$ In scope by architecture, but weights and code are
not publicly available; see below.}
\end{table}

\paragraph{Systems outside the class.} A natural question is whether causal, KV-cached video restoration models admit our intervention in general. They do not, and the distinction our assumptions capture is between models that are block-causal within a fixed-length clip and models that are streaming. InstantViR~\citep{bai2026instantvir} is representative of the former: it is a unified latent-space inverse-problem solver (super-resolution, deblurring and inpainting under one model) designed for clips of a fixed length, with a correspondingly fixed cache horizon, and it conditions on the degraded observation by using it to initialise the denoising trajectory. Both
choices are well matched to that problem setting, and are simply orthogonal to A1 and A2: applying our method there would not probe generality across
streaming KV architectures, but a different architectural class.

\paragraph{In-class systems we could not evaluate.} InfVSR~\citep{zhang2025infvsr} is, by its own description, the closest published system to the class we target: it adapts a pretrained DiT into a causal structure, maintains a rolling
KV-cache with joint visual guidance, and distils denoising into a single step for unbounded-length inference. It satisfies A1 and A2, and we regard it as independent evidence that the design point characterised here is actively pursued rather than specific to our backbone. We are nonetheless unable to evaluate on it, either as a baseline or as a backbone: its official repository contains no implementation, and every item of its release checklist remains unchecked. Because \OURS{} is training-free and operates on a backbone's internal cache and
conditioning tensors, it cannot be applied without weights and code; no black-box or API access substitutes. 

We note the asymmetry between the two cases above: one falls outside our assumptions, the other satisfies them but is unavailable as an artefact. Since our method requires no training, adding a backbone-level evaluation on InfVSR
is a matter of inference alone, and we commit to reporting it in a future version should the model be released.

\begin{figure*}[t]
    \centering
    \renewcommand{\arraystretch}{0}
    \setlength{\tabcolsep}{2pt}
    \begin{tabular}{cccccc}
        \includegraphics[width=0.155\textwidth]{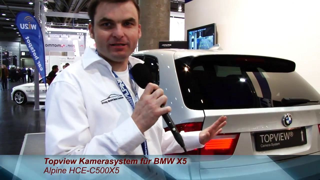} &
        \includegraphics[width=0.155\textwidth]{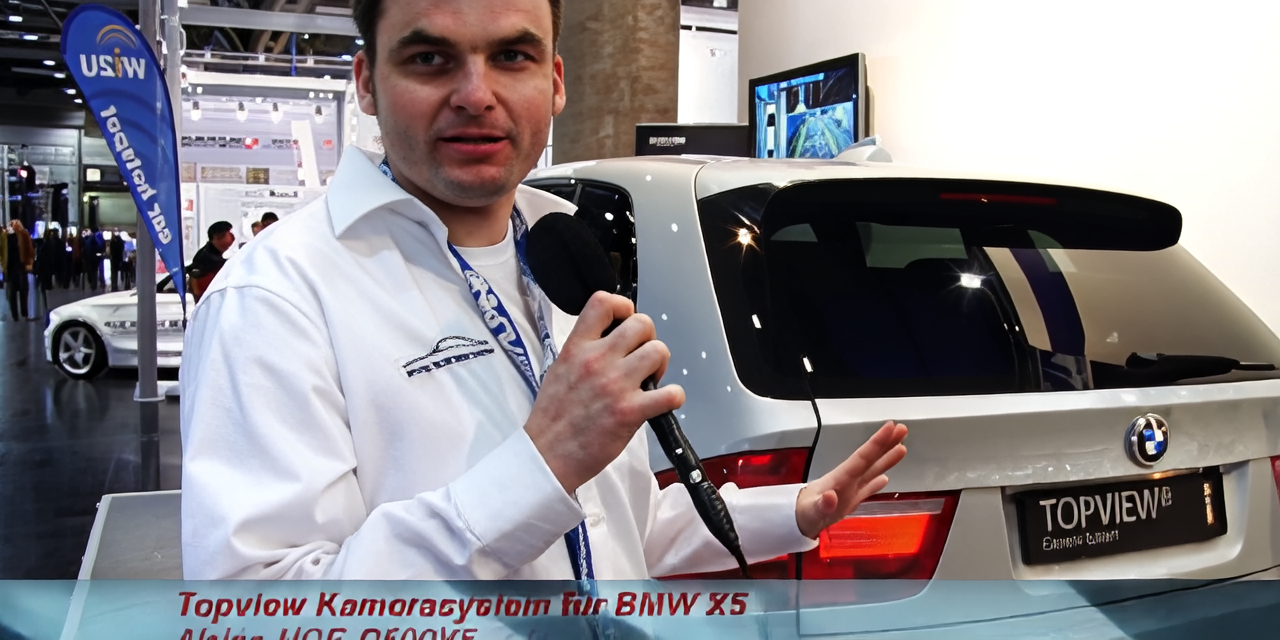} &
        \includegraphics[width=0.155\textwidth]{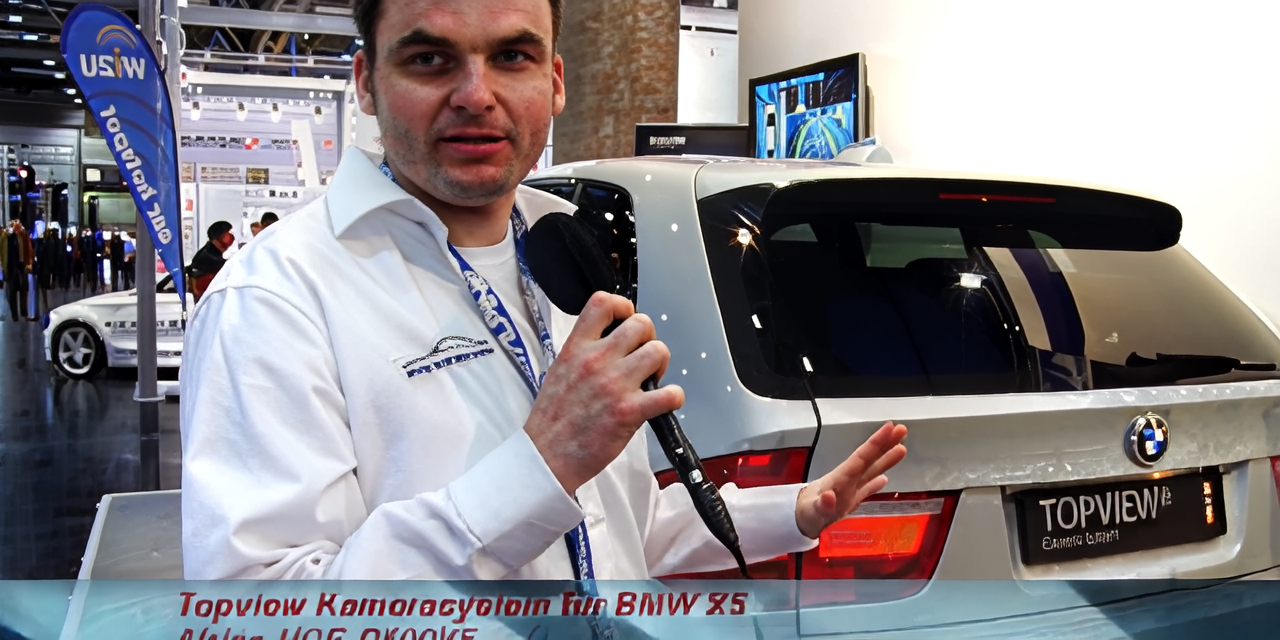} &
        \includegraphics[width=0.155\textwidth]{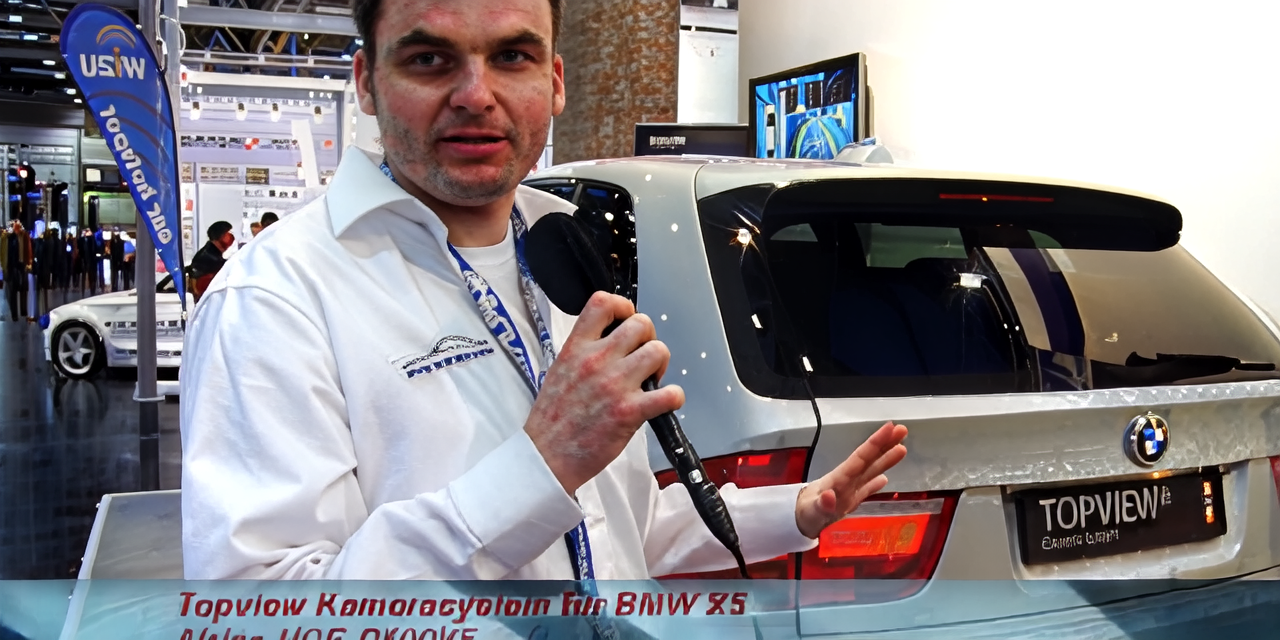} &
        \includegraphics[width=0.155\textwidth]{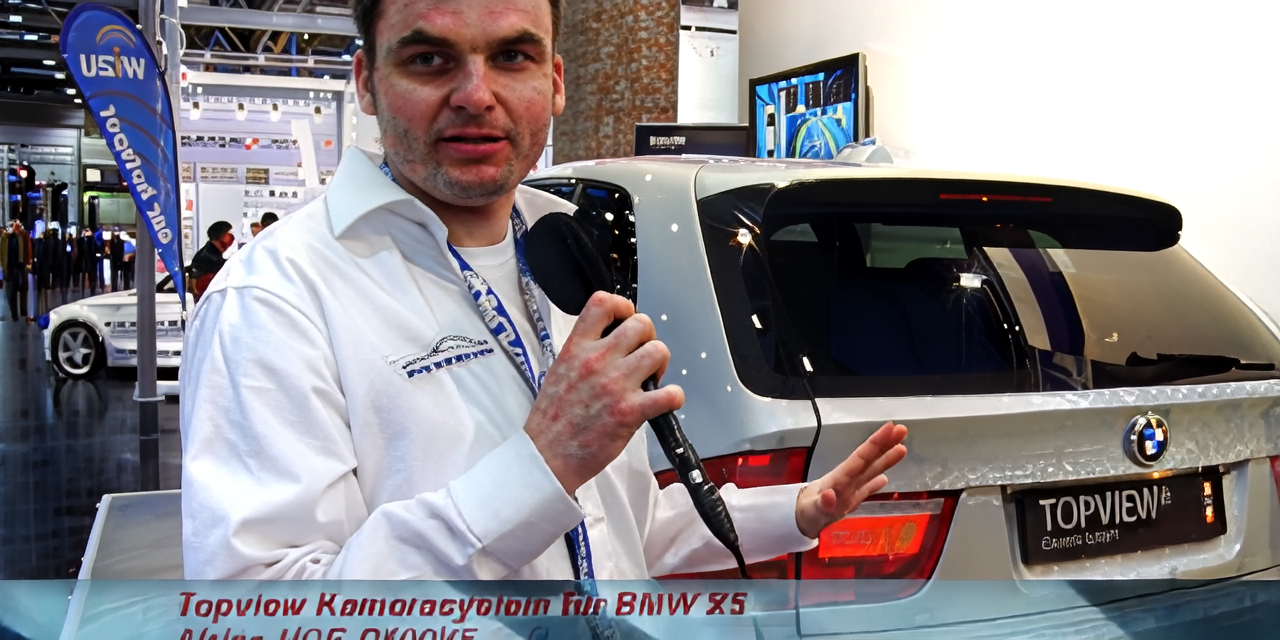} &
        \includegraphics[width=0.155\textwidth]{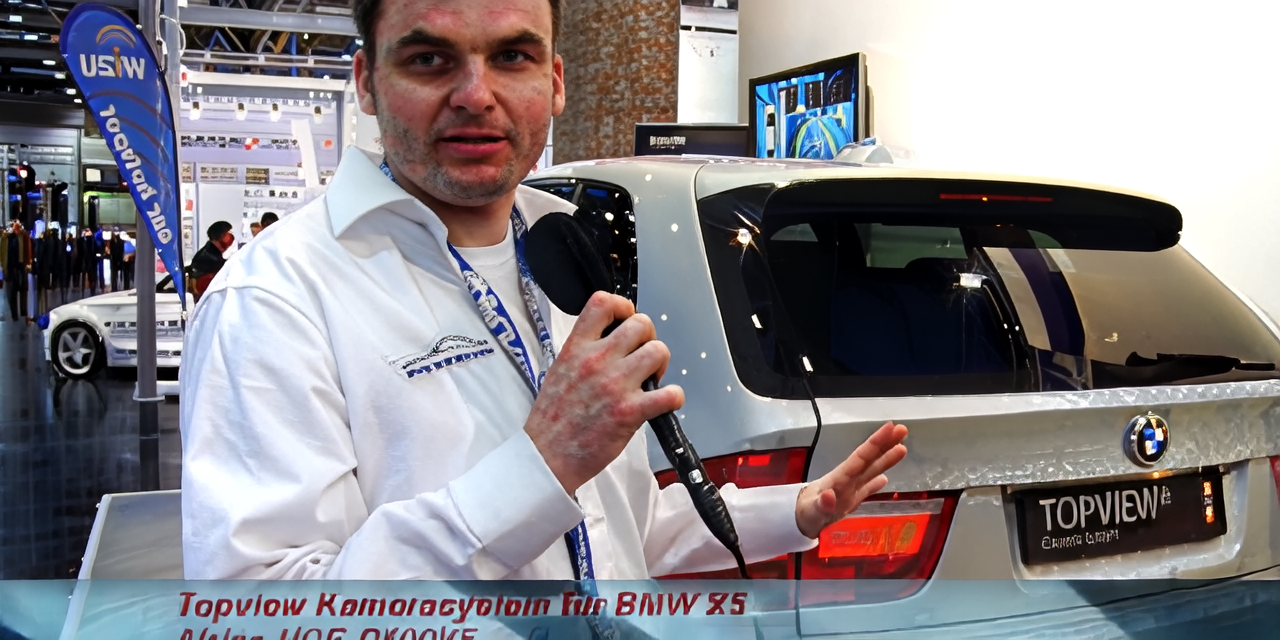} \\[4pt]
        \includegraphics[width=0.155\textwidth]{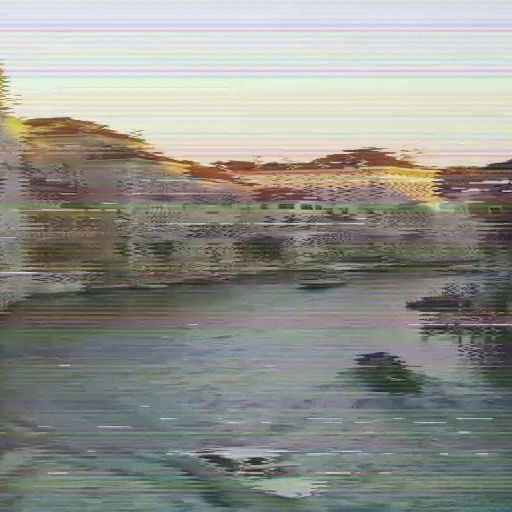} &
        \includegraphics[width=0.155\textwidth]{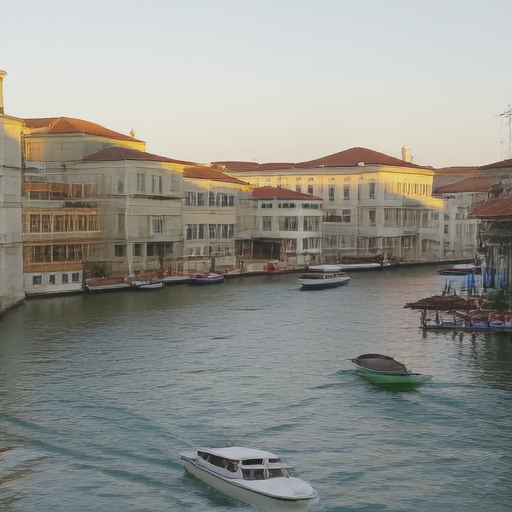} &
        \includegraphics[width=0.155\textwidth]{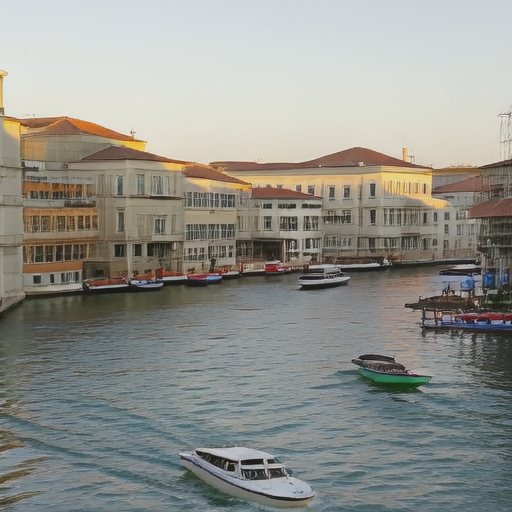} &
        \includegraphics[width=0.155\textwidth]{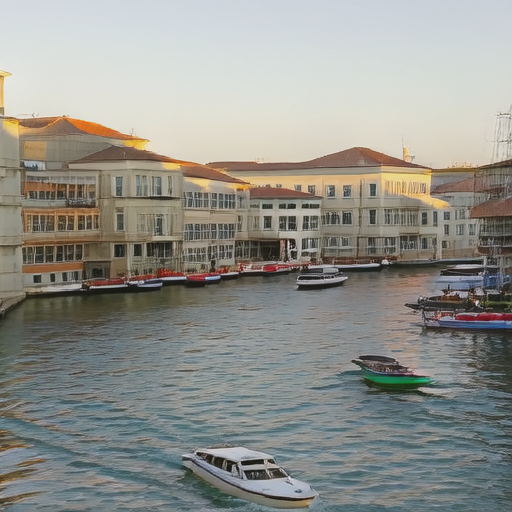} &
        \includegraphics[width=0.155\textwidth]{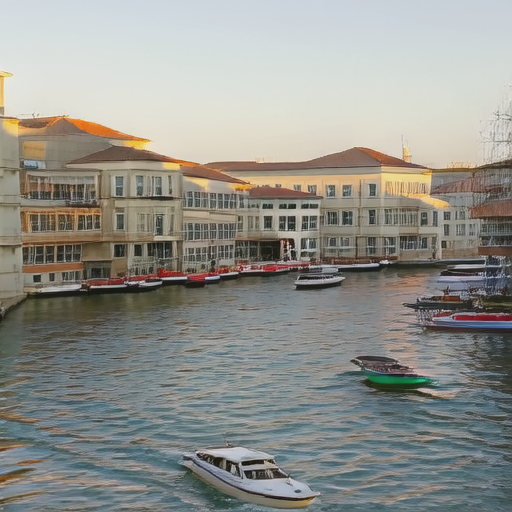} &
        \includegraphics[width=0.155\textwidth]{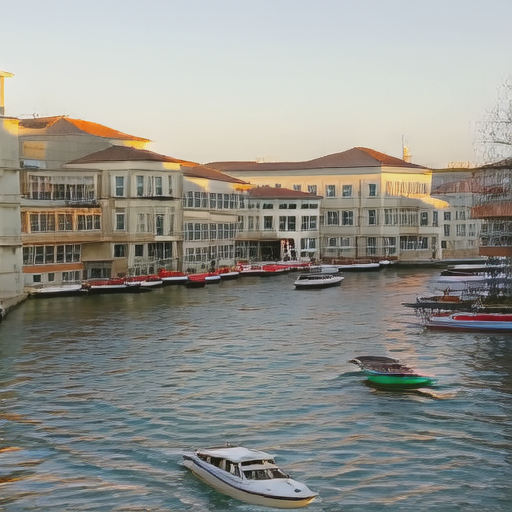} \\
        LR & Vanilla $Y^{(0)}$ & $\mathrm{it}_1$ (\OURS) & $\mathrm{it}_2$ & $\mathrm{it}_3$ & 
        $\mathrm{it}_4$
    \end{tabular}
    \caption{\textbf{Qualitative effect of Jacobi round count at the recovery chunk $t^\star$.} All columns share the identical rendering condition $x_{t^\star}$, isolating differences to what each method's memory carries forward. The vanilla baseline ($Y^{(0)}$, second column) still exhibits residual artifacts inherited from the corrupted interval preceding $t^\star$; $\mathrm{it}_1$ (\OURS) removes them. Iterating further ($\mathrm{it}_2$, $\mathrm{it}_3$, $\mathrm{it}_4$) does not recover additional true detail: instead, increasingly sharp but spurious high-frequency texture accumulates.}
    \label{fig:relaxation-qualitative-corrupt}
\end{figure*}

\end{document}